\documentclass[conference]{IEEEtran}
\usepackage[T1]{fontenc}
\usepackage[utf8]{inputenc}
\usepackage{amsmath,amssymb,amsthm,graphicx,booktabs,array,microtype}
\usepackage{cite,url,placeins,needspace,float}
\usepackage{hyperref}
\usepackage[capitalize,noabbrev]{cleveref}
\newtheorem{proposition}{Proposition}
\crefname{proposition}{Proposition}{Propositions}
\newtheorem{theorem}{Theorem}
\crefname{theorem}{Theorem}{Theorems}
\DeclareRobustCommand{\approach}{CogRouter}
\newcommand{\R}{\mathbb{R}}
\newcommand{\pool}{\mathcal{M}}

\newcommand{\normed}[1]{\operatorname{Norm}\!\left(#1\right)}

\DeclareMathOperator*{\argmax}{arg\,max}

\newcommand{\maintablecaption}{}

\newenvironment{compactexperiments}{}{}

\hypersetup{hypertexnames=false,pdftitle={Route by Think, Not Just Semantics: LLM Routing via Cognitive Embeddings},pdfauthor={Wenhao Li, Jiamei Li, Yanxin Yang, Ming Hu, Geguang Pu},hidelinks}
\title{Route by Think, Not Just Semantics: LLM Routing via Cognitive Embeddings}
\author{
\IEEEauthorblockN{Wenhao Li, Jiamei Li, Yanxin Yang, Ming Hu\textsuperscript{*}, Geguang Pu\textsuperscript{*}}
\IEEEauthorblockA{East China Normal University\\
\textsuperscript{*}Corresponding authors}
}

\begin{document}
\maketitle
\pagestyle{plain}
\thispagestyle{plain}
\begin{abstract}
Large Language Models (LLMs) exhibit highly heterogeneous capabilities across domains and tasks, making it increasingly important to route each query to the most cost-effective model that can answer it reliably. 
Existing LLM routers typically rely on textual features or Semantic Embeddings of queries. 
However, semantic similarity does not necessarily imply routing similarity. 
Specifically, semantically similar queries may require substantially different capabilities, while semantically different queries may be best handled by the same model. 
We present \approach{}, which learns query--candidate suitability from contextualized query representations and recorded response quality. A frozen Qwen3 embedding encoder supplies the query input, and a learned projection and matching head relate it to candidate capabilities. 

Each candidate is represented by combining its capability description with a learnable Cognitive Embedding derived from historical performance, capturing complementary semantic and empirical capability signals. To avoid discarding equally best routing choices, we further propose a tie-aware pairwise training strategy that preserves all tied-best candidates and avoids artificial ordering among them. 
Extensive experiments on xRouteBench and RouterBench demonstrate that \approach{} outperforms state-of-the-art LLM routing methods by up to 13.81\% and 20.09\% in routing quality.
Our code is available at \url{https://anonymous.4open.science/r/CogRouter-F45C/}.

\end{abstract}
\section{Introduction}
\label{sec:introduction}
Large language models (LLMs) have demonstrated remarkable capabilities across a broad range of tasks, including question answering, mathematical reasoning, code generation, and document understanding. 
Meanwhile, the rapidly growing LLM ecosystem has made a diverse collection of models available, ranging from compact open-source models to highly powerful proprietary models. 
However,  these models exhibit substantially different capabilities and inference costs. 
The most powerful model is not necessarily the best choice for every query, while always invoking the strongest model can incur unnecessarily high serving costs. 
This facilitates a fundamental quality and cost trade-off in real-world LLM services. 
To address this issue, LLM routing has emerged as a promising paradigm that dynamically selects an appropriate model for each query, with the goal of maintaining response quality while reducing inference cost~\cite{ding2024hybrid, ong2025routellm, hu2024routerbench}.

To enable effective model selection, existing LLM routing approaches exploit different signals to determine which candidate is most suitable for an incoming query. Typically, these methods can be broadly classified into three categories according to how the routing decision is made, i.e., LLM-based routing, feature-based routing, and relationship-based routing. LLM-based methods directly employ a generative LLM to interpret the query and select an appropriate model based on candidate descriptions or other contextual information~\cite{shen2023hugginggpt}. Feature-based methods extract textual, semantic, or difficulty-related features from the query and directly map them to model choices or expected performance through lightweight classifiers or predictors~\cite{ding2024hybrid,feng2026fusionfactory}. Relationship-based methods explicitly represent both queries and candidate models, and learn their compatibility from historical response quality, preference feedback, or other interaction signals~\cite{ong2025routellm,chen2024routerdc,feng2025graphrouter}.

However, existing routing paradigms still suffer from several limitations. 
LLM-based routing introduces additional inference cost and latency because an extra LLM invocation is required before the target model is selected. 
Its decisions can also be sensitive to prompts and model descriptions, which may not faithfully reflect the models' actual performance on a given query. 
Feature-based routing is more efficient, but textual, semantic, or difficulty-related features mainly characterize what a query is about rather than what capabilities are required to solve it. 
As a result, semantically similar queries may favor different models, while semantically different queries may require similar underlying capabilities. 
Relationship-based routing explicitly models query-model compatibility, yet its effectiveness still depends heavily on how query requirements and model capabilities are represented and how historical feedback is utilized. In particular, candidate representations may fail to emphasize the capabilities relevant to the current query, while collapsing multiple equally best models into a single target discards valid routing choices. 
Therefore, \textit{how to accurately capture the capabilities required by each query and reliably match them with candidate LLMs remains a key challenge in cost-effective LLM routing.}

The routing problem concerns which candidate can answer a query well. For example, a definition question and a multistep calculation can share a topic while favoring different models. We therefore learn candidate suitability from recorded response quality. Embeddings carry the query and candidate information; the routing supervision determines how this information is used for selection. Our prestudy in Section~\ref{sec:task-prestudy} examines this learned candidate-relative structure.

\approach{} encodes each query with frozen Qwen3-Embedding-0.6B and learns a projection for matching against candidate models. Its normalized final-token input is the encoder's standard embedding output. We use Cognitive Embeddings to describe the contextualized representations used by the router; routing-specific suitability is learned by the projection and matching head. Candidate identities capture historical performance, while encoded descriptions provide attributes whose contribution depends on the query. The model selects a candidate without generating a routing decision or probing candidate answers online. Its tied-best objective compares every observed best candidate with every strictly worse candidate and preserves all valid winners. Appendix~\ref{app:rebuttal-representations} separately examines intermediate-layer inputs and equal-capacity fusion variants.

In summary, this paper includes the following main contributions.
\begin{itemize}

\item We reveal that semantic similarity does not necessarily imply routing similarity and propose \textsc{\approach{}}, a lightweight LLM routing framework that directly exploits the Cognitive Embeddings formed during query processing and matches them with hybrid model capability representations integrating semantic descriptions and empirically learned Cognitive Embeddings.

\item \looseness=-1 We propose a tie-aware pairwise training strategy that preserves all tied-best candidates and avoids artificial ordering among them, learning preferences only between these candidates and those with strictly lower recorded quality.

\item We conduct extensive experiments on xRouteBench and RouterBench. The results demonstrate that \textsc{\approach{}} consistently outperforms state-of-the-art LLM routing methods, improving routing quality by up to 13.81\% and 20.09\%, while comprehensive ablation studies further validate the effectiveness of its key designs.
\end{itemize}

\section{Preliminary and Related Work}
\label{sec:related}
\subsection{Problem formulation}
\label{sec:preliminary}
LLM routing selects a candidate large language model for an input query. For quality-first selection before any candidate generates a response, the decision rule is
\begin{equation}
    \hat m(q)=\argmax_{m\in\pool}s(q,m),
    \label{eq:routing}
\end{equation}
where $q$ is the query, $\pool=\{m_1,\ldots,m_M\}$ contains $M$ candidate LLMs, $s(q,m)$ estimates the suitability of LLM $m$ for $q$, and $\hat m(q)$ is the selected LLM. Recorded response quality provides supervision for learning the routing score. The following approaches differ in the evidence they use and when they make the selection \cite{varangotreille2025routingsurvey,moslem2026routingsurvey}.

\subsection{Related Work}
\textbf{LLM-based Routing Methods.} HuggingGPT generates model-call plans \cite{shen2023hugginggpt}. Router-R1 learns multi-round routing and aggregation \cite{zhang2025routerr1}. FrugalGPT and AutoMix cascade models using answer-quality scores and self-verification, respectively \cite{chen2024frugalgpt,aggarwal2024automix}. LLM-Blender ranks and fuses generated responses \cite{jiang2023llmblender}. Generated plans or answers inform these decisions but add inference overhead.

\textbf{Feature-based Routing Methods.} Sentence encoders \cite{reimers2019sentencebert,gao2021simcse} and LLM-derived embeddings \cite{behnamghader2024llm2vec,wang2024textembeddings} supply Semantic Embeddings. Feature-based routers predict correctness or candidate labels \cite{shnitzer2023routing,feng2026fusionfactory}. Hybrid LLM predicts small-model sufficiency \cite{ding2024hybrid}. ZOOTER distills reward-based targets \cite{lu2024zooter}. OptLLM and CARROT predict performance for cost-aware allocation \cite{liu2024optllm,somerstep2025carrot}. BEST-Route also allocates response samples \cite{ding2025bestroute}. Hidden-state probes support error detection \cite{orgad2025knowmore}.

\textbf{Relation-based Routing Methods.} Interaction, contrastive, and graph-based routers learn query--candidate compatibility \cite{ong2025routellm,chen2024routerdc,feng2025graphrouter}. EmbedLLM learns model embeddings \cite{zhuang2025embedllm}. IRT-Router relates ability to difficulty \cite{song2025irtrouter}. ContextualRouter retrieves past performance \cite{varangotreille2026contextualrouter}, while MetaLLM and MixLLM learn selection through bandit feedback \cite{nguyen2024metallm,wang2025mixllm}.

Although existing methods improve model selection, important challenges remain in representing model suitability and constructing routing supervision. Decisions based on generated plans or responses incur additional inference overhead, while reducing each query to a single target model discards other equally best candidates. Relationship-based methods explicitly learn query--model compatibility, but the relevance of different capability signals can vary across queries. To address these challenges, \approach{} matches query Cognitive Embeddings with candidate representations that combine semantic descriptions and empirically learned Cognitive Embeddings through a query-dependent gate. Its tie-aware objective retains all observed best candidates and learns preferences only against strictly lower-quality candidates.

Our design addresses two properties of routing feedback: candidate suitability depends on the query, and the best recorded choice can be a set. Candidate matching makes the first property explicit, while best-versus-strictly-worse comparisons and equal per-query weighting preserve the second. The controlled objective comparisons in Appendix~\ref{app:rebuttal-objectives} test this supervision choice within the same matching architecture.
\label{related-work-end}

\begin{figure*}[!t]
\centering
\includegraphics[width=\textwidth]{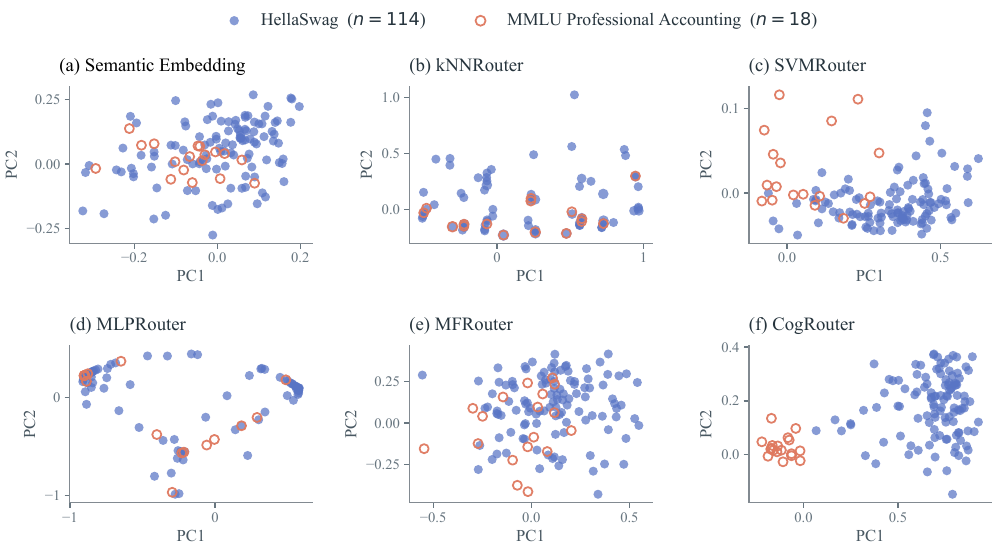}
\caption{Prestudy on the same 132 RouterBench queries. Classifier probabilities and MFRouter/\approach{} matching scores are centered and unit-normalized per query. Each PCA is fitted on the complete source-cluster test context without task labels. Filled and open circles denote tasks. Marker sizes reflect coincident same-task points. Appendix~\ref{app:task-prestudy} specifies the outputs and exploratory case selection.}
\label{fig:task-prestudy}
\end{figure*}

\section{Prestudy}
\label{sec:task-prestudy}

\noindent\textbf{Experimental Setting.}
To examine whether routing-relevant information can be captured beyond surface semantics, we conduct a prestudy on RouterBench using 132 queries, including 114 HellaSwag queries and 18 MMLU Professional Accounting queries. We focus on these two groups because they exhibit substantial overlap in the frozen Semantic Embedding space, despite requiring noticeably different knowledge and reasoning capabilities. We compare the frozen Semantic Embedding with the representations induced by several existing routers and our learned routing representations, given by the query--model matching score vectors. For visualization, each representation is projected into a two-dimensional space using PCA.

\noindent\textbf{Observation.}
As shown in Figure~\ref{fig:task-prestudy}, the frozen Semantic Embeddings of the two query groups are highly overlapped, indicating that semantic proximity alone cannot reliably distinguish their routing requirements. Similar overlap remains in several existing routing representations. In contrast, our learned routing representations yield a much clearer separation between the two groups. Quantitatively, the full-space silhouette score increases from 0.040 with the frozen Semantic Embedding to 0.583 with our learned routing representations. This result provides initial evidence that our method learns routing-relevant distinctions that are not well reflected by conventional semantic features.

\noindent\textbf{Our Idea.}
This observation motivates learning suitability before selecting a model. The displayed comparison concerns frozen inputs and supervised candidate-score vectors. To examine the inputs directly, Appendix~\ref{app:rebuttal-visualization} compares standard encoder outputs with intermediate-layer representations on identical queries and quantifies their neighborhoods in the original feature spaces. On the two illustrated settings, internal-layer neighborhoods yield higher routing quality with a fixed nearest-neighbor rule, providing evidence beyond the two-dimensional plots.

\section{Methodology}
\label{sec:method}

\subsection{Overview}
\label{sec:method-overview}
\begin{figure*}[!t]
\centering
\includegraphics[width=\textwidth]{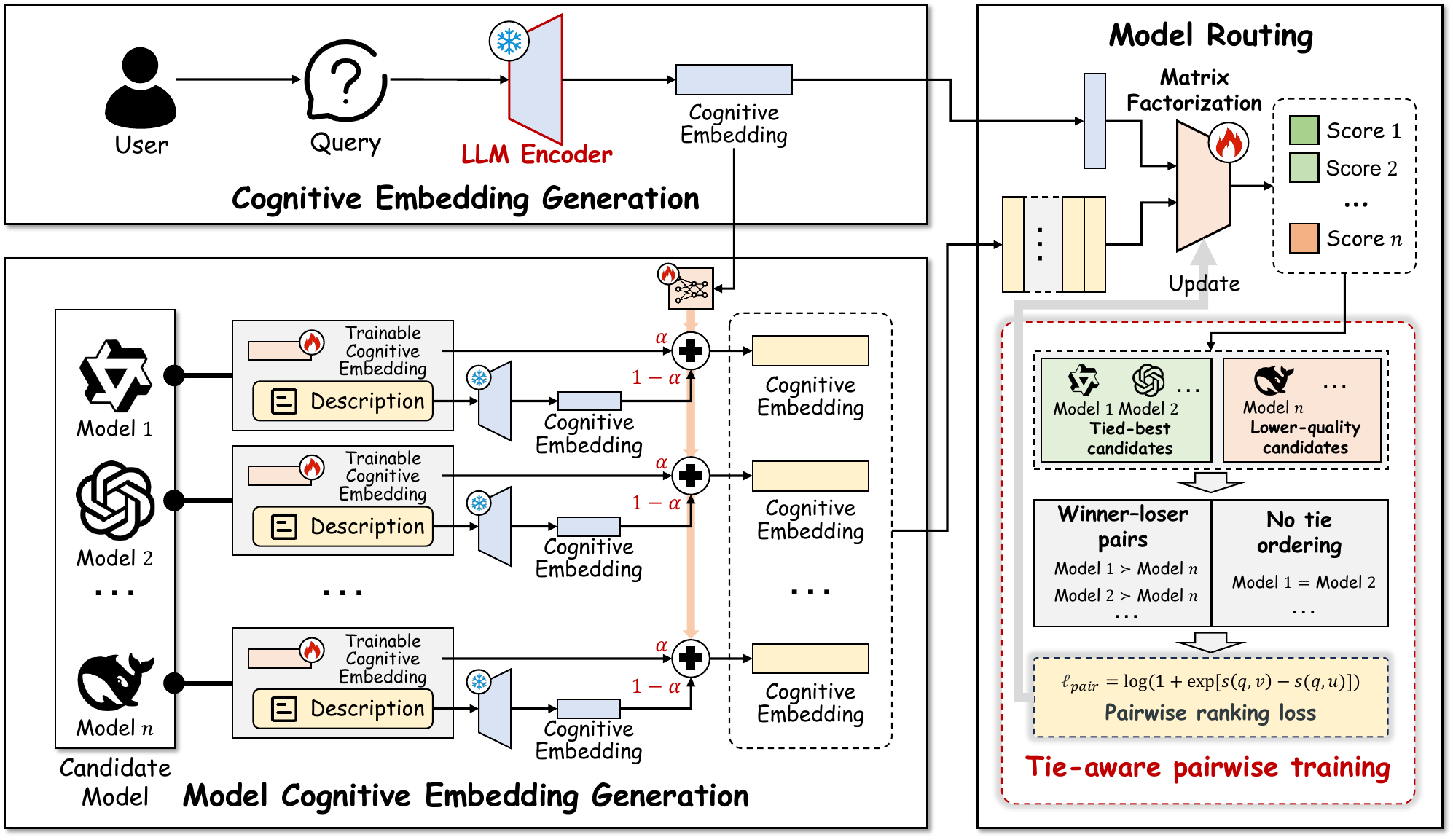}
\caption{Overview of \approach{}. Cognitive Embedding extraction, query-gated candidate fusion, and matching produce routing scores. Training pairs are defined by recorded response quality. Tied winners remain valid choices without an ordering or equality constraint on their predicted scores. Frozen and trainable components are marked by snowflakes and flames, respectively.}
\label{fig:cogrouter-framework}
\end{figure*}

\approach{} learns which candidate is suited to a query from recorded answer quality (Figure~\ref{fig:cogrouter-framework}). First, a frozen encoder represents the query and a learned projection prepares it for matching. Second, each candidate combines a learned identity with an encoded description, weighted by a query-dependent gate. Third, a matching head scores the candidates and selects the highest score. Training learns these components by comparing every observed best candidate with every strictly worse candidate, preserving all tied-best choices.

We introduce notation alongside each step. The input is a query $q$ and a pool $\pool=\{m_1,\ldots,m_M\}$ of candidate models. Each candidate has a description $t_m$; training additionally uses its recorded answer quality $y_{qm}$.

\subsection{Cognitive Embedding Generation}
\label{sec:query-embedding}
We extract contextualized hidden states from the frozen Qwen3-Embedding-0.6B Transformer backbone \cite{zhang2025qwen3embedding} as query Cognitive Embeddings. This model adapts the decoder-style Qwen3 backbone for text embedding. We run all $L=28$ Transformer layers in a forward pass without generating a routing decision or answer. Let $h_{q,T_q}^{(L)}\in\R^D$ be its final-layer state at the last non-padding token, with $D=1024$. The Cognitive Embedding and its routing projection are
\begin{equation}
x_q=\normed{h_{q,T_q}^{(L)}},\qquad z_q=W_qx_q\in\R^H,
\label{eq:query-state-embedding}
\end{equation}
where $W_q\in\R^{H\times D}$ is learned, $H=128$, and $\operatorname{Norm}(v)=v/\max(\|v\|_2,10^{-12})$. The two vectors serve different roles: $x_q$ is the frozen encoder input to the router, while $z_q$ is the projection learned from answer-quality feedback. Last-valid-token pooling and L2 normalization follow the encoder's standard embedding extraction. The learned $z_q$ drives candidate fusion and matching. Appendix~\ref{app:rebuttal-representations} reports the extraction audit and input controls; Appendix~\ref{app:training-configuration} gives encoder settings.

\subsection{Model Cognitive Embedding Generation}
\label{sec:model-embedding}
We represent each candidate using two sources of information. Its learned identity $p_m^{\mathrm{id}}\in\R^H$ captures performance patterns in routing feedback. Its description $t_m$ supplies candidate attributes. The same frozen encoder and pooling rule produce $d_m\in\R^D$, which is projected to $c_m=\normed{W_cd_m}\in\R^H$. The identity and projected description thus share the query projection's dimension and can be combined for matching.

\paragraph{Query-gated fusion.}
For a given query, one scalar gate weights description information for all candidates.
\begin{align}
g(q)&=\sigma(w_g^\top z_q+b_g),\\
p_m(q)&=\normed{\normed{p_m^{\mathrm{id}}}+\lambda g(q)c_m},
\label{eq:profile-free-candidate}
\end{align}
Here $\sigma$ is the logistic sigmoid and $\lambda=1$. A larger $g(q)$ increases the description contribution to the fused candidate vector $p_m(q)$. The figure's weights $\alpha$ and $1-\alpha$ express the same pre-normalization ratio, with $\alpha=1/(1+\lambda g(q))$. Descriptions and their projections can be cached; the gate makes their contribution depend on the current query.

\subsection{Model Routing}
\label{sec:matching-selection}
The matching head combines the learned query vector $z_q$ and fused candidate vector $p_m(q)$ to produce one suitability score per candidate.
\begin{equation}
s(q,m)=w_s^\top\bigl(z_q\odot p_m(q)\bigr),
\label{eq:profile-free-score}
\end{equation}
where $w_s\in\R^H$ is learned and $\odot$ denotes elementwise multiplication. The score measures the compatibility learned from response-quality feedback. For quality-first routing, the selected model is
\begin{equation}
\widehat m(q)=\argmax_{m\in\pool}s(q,m).
\label{eq:method-selection}
\end{equation}
Only the selected candidate is called to generate an answer. The quality--cost settings combine these scores with expected candidate costs as specified in Appendix~\ref{app:cost-tradeoffs}. With projected descriptions cached, the matching head requires $O(DH+MH)$ operations after query encoding, comprising $O(DH)$ for query projection and $O(MH)$ for candidate fusion and scoring.

\subsection{Tie-aware Pairwise Training}
\label{sec:tied-training}
\paragraph{Preserving all tied-best candidates.}
For recorded qualities $(1,1,0)$, both $m_1$ and $m_2$ are valid best choices. We train on $(m_1,m_3)$ and $(m_2,m_3)$, leaving the two winners unordered. More generally, we collect every exact-best candidate in $\mathcal W(q)$ and every strictly worse candidate in $\mathcal L(q)$:
\begin{equation}
\begin{aligned}
\mathcal W(q)&=\{m:y_{qm}=\max_j y_{qj}\},\\
\mathcal L(q)&=\{m:y_{qm}<\max_j y_{qj}\}.
\end{aligned}
\label{eq:profile-free-winners}
\end{equation}
A tie is exact equality of recorded quality; predicted scores of tied winners need not be equal. The lower-quality set may contain different quality values. Each member is compared with the winners, without imposing comparisons within either set.

\paragraph{Pairwise ranking objective.}
For each pair $(u,v)\in\mathcal W(q)\times\mathcal L(q)$, we use the logistic ranking loss $\ell_q(u,v)=\log(1+\exp[s(q,v)-s(q,u)])$ \cite{rendle2009bpr}. Averaging the comparisons within each query gives
\begin{equation}
\begin{aligned}
\mathcal J={}&\sum_{q:\mathcal L(q)\ne\emptyset}
\frac{1}{|\mathcal W(q)||\mathcal L(q)|}
\sum_{u\in\mathcal W(q)}\sum_{v\in\mathcal L(q)}\\
&\log\!\left(1+\exp\left[s(q,v)-s(q,u)\right]\right).
\end{aligned}
\label{eq:profile-free-loss}
\end{equation}
Averaging within each query gives it total weight one, so queries with more comparison pairs do not dominate the objective. An all-tied query supplies no preference pair. Minimizing the loss increases winner--loser score margins while retaining all observed best candidates as valid choices.

\paragraph{Parameter updates.}
Training updates both projections, candidate identities, the query gate, and the scoring head. Minibatch losses are normalized by their pair-weight sums, and checkpoints are selected on a separate validation split. Appendix~\ref{app:current-theory} provides gradients, the query-weighting analysis, and a loss-based bound on selecting a lower-quality candidate.

\begin{compactexperiments}
\setlength{\parskip}{1pt plus 1pt minus 1pt}
\section{Experiments}
\label{sec:experiments}
We implemented \approach{} with LLMRouter~\cite{feng2026llmrouter}.

\subsection{Experimental Settings}
\paragraph{Datasets.}
We evaluate \approach{} on two benchmarks, xRouteBench~\cite{feng2026llmrouter} and RouterBench~\cite{hu2024routerbench}. From xRouteBench, we select five datasets, Generic, LoCoMo, Geometry3K, MathVista, and TimeSeries. These datasets share 18 candidate LLMs and contain 4,331 test queries, with 3,729, 314, 61, 100, and 127 queries, respectively. RouterBench contains 11 candidate LLMs and 7,299 test queries. We use its cleaned split with disjoint query texts between training and testing. The complete candidate lists are provided in Table~\ref{tab:candidate-pools} in Appendix~\ref{app:candidate-inventory}.

\paragraph{Baselines.}
We compare \approach{} with 11 baselines on xRouteBench and eight on RouterBench. Following the categories in Section~\ref{sec:related}, CausalLM is an LLM-based router~\cite{feng2026llmrouter}. KNNRouter, SVMRouter, and MLPRouter~\cite{feng2026fusionfactory}, together with Hybrid-LLM~\cite{ding2024hybrid}, are feature-based routers. MFRouter~\cite{ong2025routellm}, RouterDC~\cite{chen2024routerdc}, and GraphRouter~\cite{feng2025graphrouter} are relation-based routers. EloRouter uses global pairwise ratings~\cite{bradley1952rank}, while Smallest-LLM and Largest-LLM are fixed-selection controls~\cite{feng2026llmrouter}. RouterBench includes the same baselines except Hybrid-LLM and the two fixed-selection controls. We retain each method's archived training configuration to accommodate differences in estimators, objectives, and optimization dynamics. All methods share evaluation queries, candidate pools, and metrics. Appendix~\ref{app:baseline-provenance} records implementation provenance.

\paragraph{Evaluation Metrics.}
For xRouteBench, quality averages recorded $[0,1]$ scores within a domain and then weights the five domain means equally. For RouterBench, all 7,299 test queries are~weighted~equally.

\paragraph{Implementation Details.}
Each xRouteBench domain has a separately trained head. The final router uses Cognitive Embeddings obtained from normalized last-token hidden states of the frozen Qwen3-Embedding-0.6B backbone \cite{zhang2025qwen3embedding} and selects checkpoints by validation pair loss on a frozen query-text split. Table~\ref{tab:hparams} in Appendix~\ref{app:training-configuration} lists the preprocessing, architecture, optimization, and checkpoint-selection settings. xRouteBench descriptions are stored model-attribute strings. RouterBench descriptions contain candidate identifiers, so their semantic content is more limited.

\subsection{Routing Quality}
\label{sec:quality-results}
To evaluate routing quality, we compare \approach{} with the baselines on the five-domain xRouteBench subset and full RouterBench, using the candidate pools and evaluation queries specified above. As shown in Table~\ref{tab:five-domain-quality}, \approach{} achieves $53.98\%$ macro quality over multiple random seeds, with the highest displayed mean in each of the five domains.

\begin{table}[!t]
\centering\maintablecaption\footnotesize\setlength{\tabcolsep}{2pt}
\caption{Routing quality on the five-domain xRouteBench subset (4,331 requests). Macro equally weights the five domains. Bold denotes column maxima.}
\label{tab:five-domain-quality}
\begin{tabular}{lrrrrrr}
\toprule
Router & Generic & LoCoMo & Geo3K & \shortstack{Math\\Vista} & \shortstack{Time\\Series} & Macro \\
\midrule
Smallest-LLM & 57.55\% & 25.44\% & 27.87\% & 35.00\% & 49.61\% & 39.09\% \\
Largest-LLM & 70.29\% & 26.59\% & 37.70\% & 33.00\% & 45.67\% & 42.65\% \\
kNNRouter & 60.66\% & 25.76\% & 26.23\% & 39.00\% & 52.76\% & 40.88\% \\
SVMRouter & 59.53\% & 25.44\% & 26.23\% & 35.00\% & 49.61\% & 39.16\% \\
MLPRouter & 61.34\% & 25.97\% & 29.51\% & 34.00\% & 51.18\% & 40.40\% \\
CausalLM & 59.41\% & 22.20\% & 22.95\% & 34.00\% & 39.37\% & 35.59\% \\
EloRouter & 57.55\% & 25.44\% & 27.87\% & 35.00\% & 49.61\% & 39.09\% \\
Hybrid-LLM & 65.06\% & 26.00\% & 32.79\% & 37.00\% & 53.54\% & 42.88\% \\
RouterDC & 76.03\% & 20.93\% & 34.43\% & 42.00\% & 63.78\% & 47.43\% \\
GraphRouter & 62.52\% & 25.40\% & 27.87\% & 35.00\% & 50.39\% & 40.24\% \\
MFRouter & 61.24\% & 25.08\% & 27.87\% & 39.33\% & 51.97\% & 41.10\% \\
\approach{} & \textbf{78.21\%} & \textbf{27.39\%} & \textbf{45.36\%} & \textbf{52.00\%} & \textbf{66.93\%} & \textbf{53.98\%} \\
\bottomrule
\end{tabular}

\end{table}

As shown in Figure~\ref{fig:routerbench-quality}, \approach{} reaches $78.20\%$ quality on full RouterBench over multiple random seeds. The matched identity-only head instead reaches $78.14\%$. Its different training protocol makes it a separate component control.

\begin{figure}[!b]
\centering
\includegraphics[width=\linewidth,trim={0.00bp 3.15bp 0.00bp 0.00bp},clip]{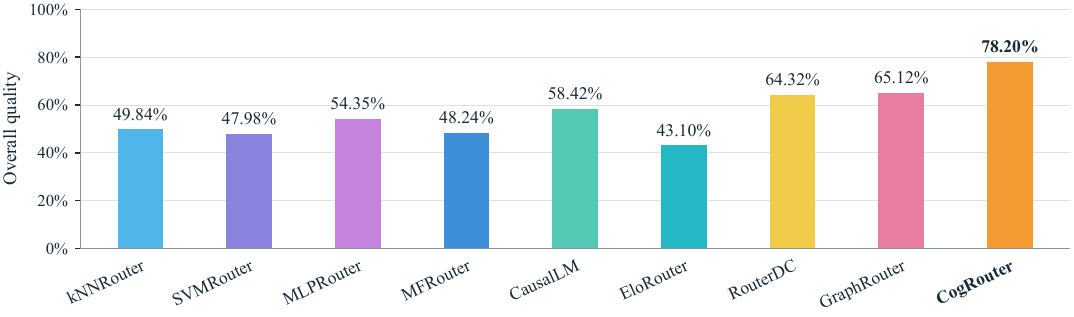}
\caption{Overall routing quality on all 7,299 RouterBench test queries. Each query receives equal weight. \approach{} and MFRouter average \mbox{repeated training runs}.}
\label{fig:routerbench-quality}
\end{figure}

\subsection{Supervision and Representation Controls}
\label{sec:profile-ablations}
\paragraph{Supervision and representation controls.}
To isolate the effects of supervision and representation, we compare three configurations in the original five-domain experiment. All three configurations share the 1,024-dimensional features, candidate pool, frozen query-text split, initialization seed, optimizer, and validation-loss selection rule. Each run allows at most 20 epochs with patience three. The fixed-winner control retains one deterministic tied winner per query and compares it only with strict losers, preserving pair-row counts and weights. The tied-best control retains every tied winner. The third configuration additionally enables query-gated descriptions. Appendix~\ref{app:standalone-five-config} specifies the controlled changes and training settings. As shown in Table~\ref{tab:core-ablation}, retaining tied-best targets improves mean quality in the five-domain~supervision~control.

\begin{table}[t]
\centering\maintablecaption\small
\caption{Original standalone five-domain ablation, multiple random seeds. All rows use the same archived features and split, at most 20 epochs, patience three, and validation-loss checkpoint selection.}
\label{tab:core-ablation}
\begin{tabular}{lc}
\toprule
Configuration & Five-domain macro \\
\midrule
Identity-only + fixed winner & 53.03\% \\
Identity-only + tied-best & 53.72\% \\
Tie + gated descriptions & 53.88\% \\
\bottomrule
\end{tabular}

\end{table}

\paragraph{Query-gated descriptions.}
To assess the contribution of query-gated descriptions, we compare additional quality-first controls on both benchmarks. Here, \emph{No Tie} denotes a query--model matching baseline trained without tied-best augmentation, rather than the fixed-winner control above. No Tie (no gate) uses learned candidate identities alone. No Tie + gate additionally uses model descriptions and their query-dependent gate. As shown in Table~\ref{tab:quality-ablation-both}, adding descriptions and their query-dependent gate raises five-domain macro quality from $41.10\%$ to $42.05\%$ and RouterBench quality from $48.24\%$ to $49.42\%$. The two \approach{} variants compare identity-only representations with gated descriptions under our training settings. Appendix~\ref{app:current-results} gives the configuration details.

\begin{table}[t]
\centering\maintablecaption\small
\caption{Quality-first controls averaged over three runs. xRouteBench equally weights the five domains. RouterBench equally weights its test queries. No Tie denotes a query--model matching baseline without tied-best augmentation. ``+ gate'' adds model descriptions and their \mbox{query gate}.}
\label{tab:quality-ablation-both}
\label{tab:current-routerbench-cost}
\begin{tabular}{lcc}
\toprule
Configuration & xRouteBench $\uparrow$ & RouterBench $\uparrow$ \\
\midrule
No Tie (no gate) & 41.10\% & 48.24\% \\
No Tie + gate & 42.05\% & 49.42\% \\
\approach{} w/o descriptions & 53.94\% & 78.14\% \\
\approach{} & \textbf{53.98\%} & \textbf{78.20\%} \\
\bottomrule
\end{tabular}

\end{table}

\subsection{Call Cost and Quality--Cost Trade-offs}
\label{sec:routing-cost}
\label{sec:compute-results}
To evaluate quality--cost trade-offs, we apply five inference preferences to archived checkpoints of \approach{} and the score-based baselines without retraining. Figure~\ref{fig:method-quality-cost} displays four selected methods for readability, while Table~\ref{tab:current-cost-metrics} retains the full measured comparison.

\begin{table}[!t]
\centering\maintablecaption\footnotesize\setlength{\tabcolsep}{2pt}
\caption{Quality--cost summaries with shared fixed references, using all five settings per swept method. Fixed policies and CausalLM retain one setting. Higher/lower values are better for $\uparrow$/$\downarrow$. AIQ is quality. CQT uses USD/1K requests. $\dagger$ indicates that the fixed-reference envelope determines AIQ rather than equal router quality. Definitions and limitations are in Appendix~\ref{app:current-cost-metrics}.}
\label{tab:current-cost-metrics}
\begin{tabular}{lrrrrrr}
\toprule
\multicolumn{7}{l}{\textit{Five-domain xRouteBench}} \\
Method & \shortstack{Raw\\mAPGR $\uparrow$} & \shortstack{Clipped\\$\uparrow$} & CEI $\uparrow$ & AIQ $\uparrow$ & \shortstack{CQT50\\$\downarrow$} & \shortstack{CQT80\\$\downarrow$} \\
\midrule
Smallest-LLM & 0.441 & 0.441 & 44.10 & 44.45\%$^{\dagger}$ & 0.191 & 0.273 \\
Largest-LLM & 0.500 & 0.500 & 50.00 & 44.45\%$^{\dagger}$ & 0.173 & 0.266 \\
kNNRouter & 0.437 & 0.437 & 43.69 & 44.45\%$^{\dagger}$ & 0.192 & 0.274 \\
SVMRouter & 0.444 & 0.444 & 44.39 & 44.45\%$^{\dagger}$ & 0.190 & 0.273 \\
MLPRouter & 0.420 & 0.420 & 42.03 & 44.45\%$^{\dagger}$ & 0.197 & 0.276 \\
CausalLM & 0.368 & 0.368 & 36.83 & 44.45\%$^{\dagger}$ & 0.214 & 0.282 \\
EloRouter & 0.441 & 0.441 & 44.10 & 44.45\%$^{\dagger}$ & 0.191 & 0.273 \\
Hybrid-LLM & 0.331 & 0.331 & 33.12 & 44.45\%$^{\dagger}$ & 0.234 & 0.291 \\
RouterDC & 0.398 & 0.398 & 39.81 & 44.52\% & 0.211 & 0.306 \\
GraphRouter & 0.475 & 0.475 & 47.49 & 44.45\%$^{\dagger}$ & 0.180 & 0.269 \\
MFRouter & 0.418 & 0.418 & 41.84 & 44.45\%$^{\dagger}$ & 0.198 & 0.276 \\
\midrule
\textbf{\approach{}} & \textbf{1.751} & \textbf{0.922} & \textbf{92.25} & \textbf{51.25\%} & \textbf{0.044} & \textbf{0.057} \\
\midrule
\multicolumn{7}{l}{\textit{RouterBench}} \\
Method & \shortstack{Raw\\mAPGR $\uparrow$} & \shortstack{Clipped\\$\uparrow$} & CEI $\uparrow$ & AIQ $\uparrow$ & \shortstack{CQT50\\$\downarrow$} & \shortstack{CQT80\\$\downarrow$} \\
\midrule
kNNRouter & 0.682 & 0.682 & 68.25 & 62.97\% & 0.693 & 2.237 \\
SVMRouter & 0.673 & 0.673 & 67.32 & 62.52\% & 0.784 & 2.274 \\
MLPRouter & 0.701 & 0.701 & 70.14 & 63.95\% & 0.520 & 2.168 \\
MFRouter & 0.673 & 0.673 & 67.33 & 62.53\% & 0.782 & 2.273 \\
CausalLM & 0.770 & 0.770 & 76.99 & 67.10\% & 0.173 & 1.782 \\
EloRouter & 0.627 & 0.627 & 62.72 & 60.35\% & 1.100 & 2.400 \\
RouterDC & 0.576 & 0.576 & 57.60 & 58.92\% & 1.348 & 2.581 \\
GraphRouter & 0.842 & 0.842 & 84.19 & 70.51\% & \textbf{0.141} & 1.008 \\
\midrule
\textbf{\approach{}} & \textbf{0.897} & \textbf{0.895} & \textbf{89.53} & \textbf{73.14\%} & 0.159 & \textbf{0.379} \\
\bottomrule
\end{tabular}

\end{table}

\paragraph{Moderate cost penalties.}
To assess how a moderate cost penalty affects routing quality, we compare quality-only selection with $(\alpha,\beta)=(0.8,0.2)$ on both benchmarks. As shown in Figure~\ref{fig:method-quality-cost} and Table~\ref{tab:current-cost-preferences}, moving from quality-only selection to $(\alpha,\beta)=(0.8,0.2)$ cuts xRouteBench call cost by $49.62\%$ for a $1.28$-point quality loss. On RouterBench it saves $66.02\%$ but loses $6.98$ points. Thus a moderate cost weight preserves most quality on xRouteBench, whereas RouterBench requires a larger quality concession.

\paragraph{Stronger cost penalties.}
To examine the effect of increasing the cost penalty, we compare the RouterBench settings $\alpha=0.6$ and $\alpha=0.2$. As shown in Table~\ref{tab:current-cost-preferences}, reducing $\alpha$ from $0.6$ to $0.2$ lowers cost only from $\$0.226$ to $\$0.212$ per 1,000 requests while sacrificing another $2.44$ quality points. Within the measured sweep, much of the cost reduction is already obtained at $\alpha=0.6$. Pushing the penalty further mainly gives up quality.

\paragraph{Average quality and low-budget efficiency.}
To compare average quality and low-budget efficiency, we examine AIQ and CQT50 for \approach{} and GraphRouter on RouterBench. As shown in Table~\ref{tab:current-cost-metrics}, \approach{} has higher AIQ than GraphRouter ($73.14\%$ versus $70.51\%$), while GraphRouter has lower CQT50 ($\$0.141$ versus $\$0.159$ per 1,000 requests). Thus \approach{} offers higher average quality over the reference budget interval, but this does not imply superiority at every budget. These summaries now use all five preferences for both methods. The shared inference cost penalty retains each method's original training settings. CEI and CQT additionally depend on interpolation knots. Appendix~\ref{app:cost-tradeoffs} specifies sweep coverage, metric definitions, and \approach{}'s expected-mixture summaries. Appendix~\ref{app:compute-results} reports offline preparation costs.

\begingroup
\subsection{Controlled Inputs, Supervision and Transfer}
\label{sec:revision-controls}
\paragraph{Representation choice with a fixed router}
To isolate the query input, we fix encoder weights, candidate representations, matching architecture, objective, initialization, query order, training budget and validation rule. All inputs use last-valid-token pooling and L2 normalization. The original Qwen input is its standard final output; a same-forward audit confirms identical extraction on all 7,299 RouterBench test queries. We separately test intermediate-layer inputs and equal-capacity fusion variants. Generic and RouterBench are exploratory cases selected after the six-setting layer comparison; the internal layers are selected using source-validation quality.

\begin{table}[!t]
\centering\maintablecaption\footnotesize\setlength{\tabcolsep}{3pt}
\caption{Selected representation controls. Quality (\%) is mean $\pm$ SD over three runs. Internal layers are 14 for Generic and 21 for RouterBench. Fusion arms share head capacity.}
\label{tab:rebuttal-layers}\label{tab:rebuttal-fusion}
\begin{tabular}{lrr}
\toprule Query input & Generic & RouterBench\\\midrule
Standard final output & $78.021\pm0.124$ & $78.219\pm0.008$\\
Internal layer & $79.983\pm0.982$ & $78.327\pm0.015$\\
Final block before RMSNorm & $77.848$ & $78.227$\\\midrule
Standard + standard & $77.659\pm0.345$ & $78.242\pm0.048$\\
Standard + internal & $80.537\pm0.393$ & $78.331\pm0.022$\\
Standard + shuffled internal & $76.911\pm0.482$ & $78.204\pm0.035$\\\bottomrule
\end{tabular}
\end{table}

On Generic, layer 14 improves quality by 1.962 points; removing only the final RMSNorm does not reproduce this gain. Real internal features also improve over duplicated standard features by 2.878 points at equal head capacity. Shuffling within each data split, averaging three permutations per run, does not reproduce the improvement. These controls support useful supplementary routing information in the selected internal inputs. With cosine $k$NN ($k=10$) and training-fit neighbors only, quality increases from 73.551 to 76.118 on Generic and from 72.767 to 73.383 on RouterBench. Thus, the selected inputs also improve candidate selection without a learned matching head. Appendices~\ref{app:rebuttal-representations}--\ref{app:rebuttal-visualization} provide encoder-replacement controls and direct input visualizations.

Figure~\ref{fig:rebuttal-inputs} compares both inputs on the same 600 queries per setting, colored by the recorded quality difference between two candidates. PCA is fitted separately on training-fit features. The neighborhoods above are evaluated in the original feature spaces, so their routing gains do not depend on two-dimensional projection. Replacing the query encoder with BGE-M3 also retains competitive quality, reaching 78.287\% on Generic and 78.257\% on RouterBench with candidate inputs and downstream training fixed.

\paragraph{Supervision under matched training}
The whole-method comparisons retain released method-specific settings: neighbor retrieval, dual-contrastive learning and graph fitting require different training procedures. To isolate supervision, we instead hold the matching model fixed within each encoder condition, using Adam at 0.001, 64-query batches, dimension 128, 20 epochs and validation-quality selection. Only the objective changes. Multi-positive uses the same exact-best and strict-loser sets as Tied-best but aggregates losses differently; Quality BCE predicts recorded quality.

\begin{table}[!t]
\centering\maintablecaption\footnotesize\setlength{\tabcolsep}{3pt}
\caption{Selected matched-objective comparisons. Mean quality (\%) over three runs; uncertainty and fitting details appear in Appendix~\ref{app:rebuttal-objectives}.}
\label{tab:rebuttal-objectives}
\begin{tabular}{lrrr}
\toprule Encoder / dataset & Tied-best & Quality BCE & Multi-positive\\\midrule
Qwen / LoCoMo & 27.374 & 26.168 & 27.293\\
Qwen / Geometry3K & 43.716 & 40.437 & 43.716\\
BGE / Geometry3K & 45.902 & 42.077 & 45.355\\\bottomrule
\end{tabular}
\end{table}

Tied-best exceeds BCE by 1.206--3.825 points and matches or exceeds Multi-positive in these cases. With architecture and training fixed, the differences support the way best-versus-worse comparisons convert quality feedback into routing supervision. The description-fusion control on Generic gains 0.651 points over identities alone, with a conditional 95\% interval of $[0.151,1.141]$. Its increment over a global gate is 0.158 points, with interval $[-0.189,0.504]$. The first comparison supports adding description information; the second does not establish an independent benefit from a dynamic rather than global gate. Appendix~\ref{app:rebuttal-objectives} gives the paired-resampling procedure.

\paragraph{Transfer without target-specific fitting}
Across 20 directed transfers among five xRouteBench datasets, training and checkpoint selection use only source data and the same 18 candidates. In the selected LoCoMo$\rightarrow$Generic, TimeSeries$\rightarrow$Generic and Geometry3K$\rightarrow$MathVista directions, CogRouter reaches 71.71\%, 72.04\% and 45.67\%, exceeding the strongest of MFRouter, RouterDC and GraphRouter by 0.41, 1.39 and 3.67 points, respectively. These results show transfer of learned candidate suitability without target training or validation labels. Appendix~\ref{app:rebuttal-transfer} reports the method settings and scope of the comparison.

\paragraph{Online overhead and serving cost}
On one RTX 4090 with FP32, batch size one and two CPU threads, warm routing averages 0.027108--0.031049 seconds across six settings. RouterBench averages 0.028248 seconds with panel P95 of 0.030993 seconds; encoding and CPU matching separately average 0.027183 and 0.000350 seconds. The continuous path includes tokenization, transfers, encoding and matching; all 1,824 timed queries reproduce cached decisions. For 1,000 RouterBench requests, historical candidate calls plus routing computation cost $2.541887+0.0078466P/u$ USD, where $P$ is the hourly device-and-host price and $u$ effective serial utilization. This accounts for the router's computation in addition to candidate-call cost. Candidate generation, network, queueing and cold starts are outside the timing measurement (Appendix~\ref{app:rebuttal-efficiency}).
\endgroup

\end{compactexperiments}

\section{Limitations}
\label{sec:limitations}
Our router learns candidate-specific representations from recorded response feedback, so adding new candidate models requires updating these representations. Extending the method to support continual candidate updates and changing task distributions is a direction for future work.

\section{Conclusion}
\label{sec:conclusion}
\approach{} learns to match query Cognitive Embeddings with candidate capabilities, combining a frozen decoder-style Transformer backbone, learned candidate Cognitive Embeddings, and query-gated descriptions. Tied-best pairwise supervision retains all observed best candidates against strict losers, and a compact query-conditioned matching head uses this feedback to select an LLM before generation. The implementation performs well on the evaluated five-domain subset and RouterBench. Matched controls locate the clearest improvement in preserving tied winners over a fixed representative. The smaller gated-description effects depend on the benchmark.
\label{main-text-end}

\section*{AI use statement}
Generative AI tools assisted with method discussion, experiment design and implementation, formulation and checking of mathematical claims and proofs, interpretation of recorded results, literature discovery, manuscript drafting, LaTeX preparation, and revision. The writing workflow used OpenAI Codex and a separate model-assisted draft review. Reported numerical results were taken from experiment records and recalculated where the underlying tables were available. Citation metadata was checked against publication records. The authors retain responsibility for the scientific claims and the final submission.

\section*{Ethics statement}
This study evaluates routing decisions using previously recorded benchmark responses. Optimizing average quality and price does not establish fairness across user groups or safety for high-stakes requests. A deployment should assess these properties separately and respect the licenses and access conditions of the underlying models and data. The reported price comparisons reflect a benchmark snapshot, not a promise of current service pricing.

\section*{Reproducibility statement}
\Cref{sec:method,sec:experiments} define the score, supervision, evaluation scope, and checkpoint-selection rule. \Cref{app:standalone-five-config,app:evidence-protocols,app:cost} describe training settings, aggregation, and price metrics. The reproducibility materials provide configurations, run-level results, and scripts for the tables and figures. The five-domain and RouterBench results, including the standalone ablation, retain their source records and evaluation membership. Public data and implementation references are cited in the text.

\bibliographystyle{IEEEtran}
\bibliography{references}
\clearpage
\appendices
\section*{Appendix contents}
\phantomsection
\label{app:contents}
\pdfbookmark[0]{Appendix contents}{appendix-contents}
\noindent\hyperref[app:current-results]{\ref*{app:current-results}\quad Ablation settings}\dotfill\pageref{app:current-results}\par
\noindent\hyperref[app:current-theory]{\ref*{app:current-theory}\quad Mathematical analysis and proofs}\dotfill\pageref{app:current-theory}\par
\noindent\hyperref[app:evidence-protocols]{\ref*{app:evidence-protocols}\quad Experimental setup and evaluation metrics}\dotfill\pageref{app:evidence-protocols}\par
\noindent\hyperref[app:task-prestudy]{\ref*{app:task-prestudy}\quad Task-domain prestudy details}\dotfill\pageref{app:task-prestudy}\par
\noindent\hyperref[app:quality-results]{\ref*{app:quality-results}\quad Supplementary routing-quality results}\dotfill\pageref{app:quality-results}\par
\noindent\hyperref[app:cost-tradeoffs]{\ref*{app:cost-tradeoffs}\quad Quality--cost trade-offs}\dotfill\pageref{app:cost-tradeoffs}\par

\noindent\hyperref[app:rebuttal-representations]{\ref*{app:rebuttal-representations}\quad Controlled query representations}\dotfill\pageref{app:rebuttal-representations}\par

\noindent\hyperref[app:rebuttal-visualization]{\ref*{app:rebuttal-visualization}\quad Direct input visualizations and neighborhood routing}\dotfill\pageref{app:rebuttal-visualization}\par

\noindent\hyperref[app:rebuttal-objectives]{\ref*{app:rebuttal-objectives}\quad Matched supervision and candidate-fusion controls}\dotfill\pageref{app:rebuttal-objectives}\par

\noindent\hyperref[app:rebuttal-transfer]{\ref*{app:rebuttal-transfer}\quad Transfer between datasets}\dotfill\pageref{app:rebuttal-transfer}\par

\noindent\hyperref[app:rebuttal-efficiency]{\ref*{app:rebuttal-efficiency}\quad Online routing latency and serving cost}\dotfill\pageref{app:rebuttal-efficiency}\par

\section{Ablation settings}
\label{app:current-results}
\looseness=-1 The final model combines tied-best supervision with query-gated descriptions. This appendix specifies the training protocols for the five-domain xRouteBench \mbox{and RouterBench controls}.

\subsection{Original five-domain ablation configuration}
\label{app:standalone-five-config}
The three configurations in \cref{tab:core-ablation} are evaluated on Generic, LoCoMo, Geometry3K, MathVista, and TimeSeries, with 18 candidates and 4,331 test requests. A separate head is trained for each domain. We average domain quality with equal weights and then average across repeated training runs.

All configurations share the same frozen features, candidate pool, query-text split, and initialization within each paired run. They use 1,024-dimensional inputs, a 128-dimensional matching space, Adam with learning rate $10^{-3}$, batch size 64, and no embedding noise. Validation uses $10.00\%$ of the training queries and selects the lowest pair-loss checkpoint, with at most 20 epochs, patience three, and minimum improvement $10^{-4}$.

The fixed-winner control selects one tied-best candidate per query and keeps that choice fixed throughout training. It compares this representative only with strict losers, preserving the number and weights of training pairs. Other tied winners are not treated as negatives. The tied-best control retains all winner--strict-loser comparisons. Both controls use learned candidate identities. The third configuration adds descriptions and their query-dependent gate.

\subsection{RouterBench No Tie baseline and representation control}
The No Tie (no gate) configuration in \cref{tab:current-routerbench-cost} uses a query--model matching baseline with tied-best augmentation, candidate descriptions, and query gating disabled. The two \approach{} variants share the Qwen3 features, query-text split, candidate pool, optimization settings, and validation rule.

No Tie + gate enables the frozen candidate-description input and its query-dependent gate while retaining the No Tie loss, data, hyperparameters, and validation procedure. The description weight is one. This control tests the joint description/gate module, not gating alone.

All configurations evaluate the same 7,299 requests under quality-first inference, and Table~\ref{tab:quality-ablation-both} reports their~mean~quality.

\section{Mathematical analysis and proofs}
\label{app:current-theory}
We analyze the score and tied-best objective from Section~\ref{sec:method}. All selection statements use a finite candidate pool and a fixed tie-breaking rule. The results establish properties of the stated objective~and~score.

\subsection{Query weighting, sampling, and fixed-winner targets}
\label{app:current-objective}
Let $\mathcal J_q$ denote the contribution of query $q$ to \cref{eq:profile-free-loss}. For an informative query, write $K_q=|\mathcal W(q)|\ge1$, $L_q=|\mathcal L(q)|\ge1$, and $\omega_q=(K_qL_q)^{-1}$. Expanding its loss gives
\begin{equation}
\mathcal J_q=\frac1{K_q}\sum_{u\in\mathcal W(q)}
\underbrace{\frac1{L_q}\sum_{v\in\mathcal L(q)}\ell_q(u,v)}_{F_q(u)}.
\label{eq:current-winner-average}
\end{equation}
Here $F_q(u)$ averages the losses against strict losers. The pair weights sum to \mbox{$K_qL_q\omega_q=1$}.

\begin{proposition}[Query-balanced tied-best objective]
\label{prop:current-sampling}
Fix an informative query with finite scores. If $U$ and $V$ are independent and uniform on $\mathcal W(q)$ and $\mathcal L(q)$, then
\begin{equation}
\mathbb E_{U,V}[\ell_q(U,V)]=\mathcal J_q.
\label{eq:current-sampling}
\end{equation}
\looseness=-1 At parameter values where the pair scores are differentiable, the same equality holds for their parameter gradients. Each informative query has total weight one, irrespective of its number of ties.
\end{proposition}

\begin{proof}[Proof of Proposition~\ref{prop:current-sampling}]
Independence and uniformity give $\Pr(U=u,V=v)=1/(K_qL_q)$ for each pair. Summing the finite expectation yields
\[
\begin{aligned}
\mathbb E[\ell_q(U,V)]
&=\sum_{u\in\mathcal W(q)}\sum_{v\in\mathcal L(q)}
\frac{\ell_q(u,v)}{K_qL_q}\\
&=\mathcal J_q.
\end{aligned}
\]
The outcome-defined sets and probabilities do not depend on the model parameters. At a point where every pair score is differentiable, differentiation commutes with this finite sum, proving the gradient identity. No interchange with an infinite expectation is needed. If $L_q=0$, the query has no pairs and is excluded from the informative-query objective.
\end{proof}

A permanently chosen winner $u_0$ instead has objective $F_q(u_0)$, whose difference from the tied-best loss is exactly
\begin{equation}
F_q(u_0)-\mathcal J_q
=\frac1{K_q}\sum_{u\in\mathcal W(q)}[F_q(u_0)-F_q(u)].
\label{eq:current-fixed-winner-difference}
\end{equation}
\looseness=-1 The sign is not fixed. For two tied winners with scores $s_1=0,s_2=-1$ and a loser with $s_3=0$, choosing winner 1 gives $\log2$, whereas the tied-best loss is $[\log2+\log(1+e)]/2$. Swapping the winners' scores reverses the sign. With one winner the objectives coincide. More generally, the tied-best loss is invariant to relabeling winners and requires no preference between them.

For fixed query and parameters, the finite random variable $X=\ell_q(U,V)$ also satisfies
\begin{equation}
\begin{aligned}
\operatorname{Var}(X)
&=\mathbb E_V[\operatorname{Var}(X\mid V)]\\
&\quad+\operatorname{Var}_V\!\left(\frac1{K_q}\sum_{u\in\mathcal W(q)}\ell_q(u,V)\right).
\end{aligned}
\label{eq:current-sampling-variance}
\end{equation}
\looseness=-1 To verify this identity, expand $X-\mathbb EX=(X-\mathbb E[X\mid V])+(\mathbb E[X\mid V]-\mathbb EX)$. The cross term has expectation zero because the first term has conditional mean zero. Thus averaging all winners before sampling a loser removes the first, nonnegative variance term. Averaging both sets evaluates $\mathcal J_q$ exactly at the fixed parameters.

\subsection{Observed-selection and quality-gap bounds}
\label{app:current-selection-proof}
\begin{theorem}[Observed-selection bound]
\label{thm:current-selection}
Fix a query with $1\le M<\infty$, recorded qualities $y_{qm}\in[0,1]$, and finite scores. Let $\widehat m\in\argmax_m s(q,m)$ use any fixed tie-breaking rule. If $L_q=|\mathcal L(q)|>0$, then
\begin{equation}
\mathbf 1\{\widehat m\notin\mathcal W(q)\}
\le \min\!\left\{1,\frac{L_q\mathcal J_q}{\log 2}\right\}.
\label{eq:current-selection-bound}
\end{equation}
The recorded-quality gap $\max_m y_{qm}-y_{q\widehat m}$ is bounded by the same right-hand side. When $L_q=0$, both quantities are zero.
\end{theorem}

\begin{proof}[Proof of Theorem~\ref{thm:current-selection}]
If $\widehat m\in\mathcal W(q)$, the indicator and recorded-quality gap are both zero and the bound holds. Otherwise, $\widehat m\in\mathcal L(q)$ and maximizing the score implies $s(q,\widehat m)\ge s(q,u)$ for every $u\in\mathcal W(q)$. Consequently,
\begin{align}
\mathcal J_q
&\ge\frac1{K_qL_q}\sum_{u\in\mathcal W(q)}\ell_q(u,\widehat m)\\
&\ge\frac1{K_qL_q}\sum_{u\in\mathcal W(q)}\log 2
=\frac{\log2}{L_q}.
\end{align}
The first inequality drops nonnegative terms, and the second uses monotonicity of $t\mapsto\log(1+e^t)$ at nonnegative score differences. Thus a selected loser implies $L_q\mathcal J_q/\log2\ge1$, proving the indicator bound, including score ties resolved toward a loser. Since qualities lie in $[0,1]$, their gap is at most this indicator. If $L_q=0$, every candidate is an observed winner, so both quantities are zero, including the case $M=1$.
\end{proof}

For any finite evaluation set $\mathcal Q$ of size $N>0$, set $\mathcal J_q=0$ on all-tied queries and let $R_q=\max_m y_{qm}-\min_m y_{qm}\le1$. The proof also gives
\begin{align}
&\frac1N\sum_{q\in\mathcal Q}\mathbf1\{\widehat m(q)\notin\mathcal W(q)\}\notag\\
&\qquad\le\frac1N\sum_{q:L_q>0}\min\!\left\{1,\frac{L_q\mathcal J_q}{\log2}\right\},\\
&\frac1N\sum_{q\in\mathcal Q}\left[\max_m y_{qm}-y_{q\widehat m(q)}\right]\notag\\
&\qquad\le\frac1N\sum_{q:L_q>0}R_q\min\!\left\{1,\frac{L_q\mathcal J_q}{\log2}\right\}.
\label{eq:current-average-quality-gap}
\end{align}
Every term on the right is evaluated on the same query set as the left. A small training loss alone therefore does not supply a test-set bound. The factor $L_q$ also explains why the query-normalized loss must be sufficiently small to certify a correct selection when many strict losers are present.

\subsection{Gradients of the pair loss and minibatch objective}
\label{app:current-gradients}
For a winner--loser margin $\Delta=s(q,u)-s(q,v)$,
\begin{equation}
\begin{aligned}
\ell(\Delta)&=\log(1+e^{-\Delta}),\\
\ell'(\Delta)&=-\sigma(-\Delta),\\
\ell''(\Delta)&=\sigma(\Delta)\sigma(-\Delta)\in(0,1/4].
\end{aligned}
\label{eq:current-loss-curvature}
\end{equation}
\begin{equation}
\begin{aligned}
\nabla_\theta\ell_q(u,v)
={}&-\sigma(-\Delta)\\
&\cdot\bigl[\nabla_\theta s(q,u)-\nabla_\theta s(q,v)\bigr].
\end{aligned}
\label{eq:current-parameter-gradient}
\end{equation}
The first derivative follows from $-e^{-\Delta}/(1+e^{-\Delta})$. The second follows by differentiating the sigmoid. The chain rule yields \cref{eq:current-parameter-gradient}. This is convexity in a scalar margin, not a claim that the parameterized training problem is convex.

For a minibatch $\mathcal B$ of stored pairs, the implemented objective and gradient are
\begin{equation}
\begin{aligned}
\mathcal J_{\mathcal B}
&=\frac{\sum_{(q,u,v)\in\mathcal B}\omega_q\ell_q(u,v)}
{\sum_{(q,u,v)\in\mathcal B}\omega_q},\\
\nabla_\theta\mathcal J_{\mathcal B}
&=\frac{\sum_{(q,u,v)\in\mathcal B}\omega_q\nabla_\theta\ell_q(u,v)}
{\sum_{(q,u,v)\in\mathcal B}\omega_q}.
\end{aligned}
\label{eq:current-batch-objective}
\end{equation}
The denominator is positive for a nonempty pair batch and independent of $\theta$. Over all stored pairs it equals the number of informative queries.

\subsection{Frozen-score directional derivatives}
\label{app:current-directional}
Fix finite score vectors $s^0(q,\cdot)$ and $s^1(q,\cdot)$ before and after an intervention on the same trained head. For each pair with unequal recorded quality, define its preferred direction $t_{qij}=\operatorname{sign}(y_{qi}-y_{qj})\in\{-1,1\}$, initial margin $\Delta^0_{qij}=s^0(q,i)-s^0(q,j)$, and relative score change
\begin{equation}
c_{qij}=[s^1(q,i)-s^0(q,i)]-[s^1(q,j)-s^0(q,j)].
\end{equation}
Along the affine score path indexed by $\tau\in[0,1]$, the pair loss and its derivative are
\begin{align}
\ell_{qij}(\tau)&=\log\!\bigl(1+\exp\bigl[-t_{qij}\notag\\
&\qquad\cdot(\Delta^0_{qij}+\tau c_{qij})\bigr]\bigr),\\
\ell'_{qij}(\tau)&=-t_{qij}c_{qij}\notag\\
&\qquad\cdot\sigma[-t_{qij}(\Delta^0_{qij}+\tau c_{qij})],\\
\ell'_{qij}(0)&=-t_{qij}c_{qij}\,\sigma(-t_{qij}\Delta^0_{qij}).
\label{eq:current-directional-gradient}
\end{align}
\looseness=-1 The chain rule proves the derivative. For finite scores the sigmoid is strictly positive, so its sign is determined by $-t_{qij}c_{qij}$. A positive preferred-margin change therefore decreases that pair's loss along the entire path. A zero change leaves it constant. For tied-best training pairs, orient $i$ as a winner and $j$ as a strict loser, giving $t_{qij}=1$. An all-strict-pair diagnostic uses a different pair population and must specify its weights separately.

For any finite pair set $\mathcal P$ and fixed weights $\nu_{qij}\ge0$ summing to one, let $\mathcal A(\tau)=\sum_{\mathcal P}\nu_{qij}\ell_{qij}(\tau)$. Finite summation and the fundamental theorem of calculus give
\begin{equation}
\begin{aligned}
\mathcal A'(\tau)&=\sum_{\mathcal P}\nu_{qij}\ell'_{qij}(\tau),\\
\mathcal A(1)-\mathcal A(0)&=\int_0^1\mathcal A'(\tau)\,d\tau.
\end{aligned}
\label{eq:current-directional-endpoint}
\end{equation}
Thus a negative initial aggregate derivative certifies local decrease but need not determine the endpoint loss change when pairs move in opposite directions. The parameter $\tau$ interpolates scores. It is not the description coefficient or gate, whose effects include normalization. These identities specify frozen-score diagnostics rather than measured training trajectories.

\looseness=-1 For a fixed-gate to learned-gate score transition, a normalized diagnostic on a nonempty finite query-level strict-pair set $\mathcal P_q$ is
\begin{equation}
U_q=\frac{\sum_{(i,j)\in\mathcal P_q}\sigma(-t_{qij}\Delta^0_{qij})\,t_{qij}c_{qij}}
{\sum_{(i,j)\in\mathcal P_q}\sigma(-t_{qij}\Delta^0_{qij})}.
\label{eq:current-gate-utility}
\end{equation}
\looseness=-1 The denominator is positive for finite margins. If $\mathcal A_q$ averages these pair losses equally, then $\mathcal A'_q(0)=-U_q\sum_{\mathcal P_q}\sigma(-t_{qij}\Delta^0_{qij})/|\mathcal P_q|$. Thus positive $U_q$ indicates local loss reduction along that score transition. This is a finite-transition utility statistic, distinct from differentiation with respect to the gate itself. Queries with no strict pair have no such statistic.

\subsection{Normalized description gate and its sensitivity}
\label{app:current-gate}
Fix a query and matching parameters. Let $\epsilon=10^{-12}$, $a=w_s\odot z_q$, $\bar p_m=\operatorname{Norm}(p_m^{\mathrm{id}})$, and
\[
\begin{aligned}
u_m(g)&=\bar p_m+\lambda g c_m,\\
p_m(g)&=\frac{u_m(g)}{\max\{\|u_m(g)\|_2,\epsilon\}},\\
s_m(g)&=a^\top p_m(g).
\end{aligned}
\]
Writing $a_q=a$, when $\|u_m(g)\|_2>\epsilon$ the score sensitivity is
\begin{equation}
\frac{\partial s(q,m)}{\partial g}
=\frac{\lambda}{\|u_m\|_2}
a_q^\top\left(I-p_m p_m^\top\right)c_m.
\label{eq:current-gate-score}
\end{equation}
The normalization ensures $\|p_m(g)\|_2\le1$, so Cauchy--Schwarz gives $|s_m(g)|\le\|a\|_2$.
\looseness=-1 When $r_m(g)=\|u_m(g)\|_2>\epsilon$, differentiating $r_m$ gives $r'_m=\lambda p_m^\top c_m$. Applying the quotient rule then gives
\begin{align}
\frac{d p_m}{dg}
&=\frac{\lambda c_m}{r_m}-\frac{u_m\lambda p_m^\top c_m}{r_m^2}\notag\\
&=\frac{\lambda}{r_m}(I-p_mp_m^\top)c_m,\\
\frac{d s_m}{dg}
&=\frac{\lambda}{r_m}a^\top(I-p_mp_m^\top)c_m.
\label{eq:current-gate-full}
\end{align}
This proves \cref{eq:current-gate-score}. For $r_m<\epsilon$, normalization is linear and $d p_m/dg=\lambda c_m/\epsilon$. At $r_m=\epsilon$ the normalization map is generally not differentiable, so neither interior formula asserts a derivative there. For gate logit $h=w_g^\top z_q+b_g$, $dg/dh=g(1-g)$ and
\begin{equation}
\frac{\partial\ell_q(u,v)}{\partial h}
=-\sigma(-\Delta)\left(\frac{d s_u}{dg}-\frac{d s_v}{dg}\right)g(1-g),
\label{eq:current-gate-logit-gradient}
\end{equation}
where this partial derivative holds the effective query direction and other parameters fixed. Full parameter derivatives additionally include their other paths into the scores.

\subsection{Routing stability under score and gate changes}
\label{app:current-stability}
\begin{proposition}[Routing stability under relative score changes]
\label{prop:current-stability}
Fix a query, $M\ge2$ finite scores $s_m^0$, and a unique winner $m_*$. Let $\gamma_j=s_{m_*}^0-s_j^0>0$ for $j\ne m_*$ and let $\widehat s_m=s_m^0+\delta_m$. Selecting $j\ne m_*$ requires $\delta_j-\delta_{m_*}\ge\gamma_j$. In particular,
\begin{equation}
\begin{gathered}
\min_{j\ne m_*}\gamma_j>\max_m\delta_m-\min_m\delta_m\\
\Longrightarrow\quad\argmax_m\widehat s_m=m_*.
\end{gathered}
\label{eq:current-stability}
\end{equation}
\end{proposition}
\begin{proof}
\looseness=-1 Selecting $j$ implies $s_j^0+\delta_j\ge s_{m_*}^0+\delta_{m_*}$, which rearranges to the necessary condition. Let $\gamma=\min_{j\ne m_*}\gamma_j$ and $S=\max_m\delta_m-\min_m\delta_m$. For every competitor, $\widehat s_{m_*}-\widehat s_j=\gamma_j-(\delta_j-\delta_{m_*})\ge\gamma-S$. Strict positivity preserves the unique winner. Equality may permit a tie, so the sufficient condition is strict. A common additive score change cancels, and $M=1$ always retains its sole candidate without a margin condition.
\end{proof}

\begin{proposition}[Gate perturbations and decision margins]
\label{prop:current-gate-stability}
Fix the query and matching parameters, with $\lambda\ge0$ and $\|c_m\|_2\le1$. Let $\epsilon=10^{-12}$ be the normalization floor and $u_m(t)=\bar p_m+\lambda t c_m$, where $t$ is a scalar gate value. Suppose $\|u_m(t)\|_2\ge\rho>\epsilon$ for every candidate and every $t$ between gate values $g$ and $g'$. Then
\begin{equation}
|s_m(g')-s_m(g)|\le\frac{\lambda\|a\|_2}{\rho}|g'-g|.
\label{eq:current-gate-lipschitz}
\end{equation}
If $M\ge2$ and the winner at $g$ is unique with smallest margin $\gamma$, it remains selected at $g'$ whenever $\gamma>2\lambda\|a\|_2|g'-g|/\rho$.
\end{proposition}
\begin{proof}
On the stated interval $p_m$ is a unit vector and $I-p_mp_m^\top$ is an orthogonal projection with operator norm at most one. Equation~\ref{eq:current-gate-full} and Cauchy--Schwarz therefore give $|d s_m/dt|\le\lambda\|a\|_2\|c_m\|_2/\rho\le\lambda\|a\|_2/\rho$. Integrating this derivative over the finite interval proves \cref{eq:current-gate-lipschitz}. Each score change has absolute value at most $B=\lambda\|a\|_2|g'-g|/\rho$, so its range is at most $2B$. Proposition~\ref{prop:current-stability} then proves the decision claim. For $g'=g$ or $\lambda=0$ the bound is zero and the scores are unchanged. The positive norm bound is a condition on the whole gate interval, not just~its~endpoints.
\end{proof}

These results distinguish changes in representations from changes in decisions because the gate can move candidate directions continuously while an existing score margin preserves the selected candidate.

\subsection{Quality gains, harms, and regret}
\label{app:current-quality-identities}
For a finite candidate pool, let $u_m(q)=\mathbb E[Y_m\mid Q=q]\in[0,1]$ be measurable conditional qualities. Fix two measurable routing policies $\pi_0$ and $\pi_1$, including their tie-breaking rules, and write $[x]_+=\max(x,0)$. Define
\begin{equation}
\begin{aligned}
G(q)&=[u_{\pi_1(q)}(q)-u_{\pi_0(q)}(q)]_+,\\
H(q)&=[u_{\pi_0(q)}(q)-u_{\pi_1(q)}(q)]_+.
\end{aligned}
\end{equation}
Since $x=[x]_+-[-x]_+$ for every real $x$, the signed \mbox{quality change satisfies}
\begin{align}
&u_{\pi_1(q)}(q)-u_{\pi_0(q)}(q)=G(q)-H(q)\\
&\quad=\sum_{j\ne\pi_0(q)}[u_j(q)-u_{\pi_0(q)}(q)]\mathbf1\{\pi_1(q)=j\}.
\label{eq:current-quality-decomposition}
\end{align}
\looseness=-1 The sum has one active term when the selected model changes, and zero otherwise. Let $V(\pi)=\mathbb E_Q[u_{\pi(Q)}(Q)]$ and $R(\pi)=\mathbb E_Q[\max_m u_m(Q)-u_{\pi(Q)}(Q)]$. All terms are bounded and integrable. Taking expectations and canceling the shared oracle term yields
\begin{equation}
\begin{aligned}
V(\pi_1)-V(\pi_0)&=\mathbb E_Q[G-H],\\
R(\pi_1)-R(\pi_0)&=V(\pi_0)-V(\pi_1).
\end{aligned}
\label{eq:current-regret-identity}
\end{equation}
The reference router need not be optimal, and equal-quality switches contribute neither gain nor harm. The same algebra holds for recorded qualities $y_{qm}$ and a finite evaluation average, without identifying those records with conditional expectations.

For observed-best membership, put $b_k(q)=\mathbf1\{\pi_k(q)\in\mathcal W(q)\}$ for $k\in\{0,1\}$. Pointwise,
\begin{equation}
b_1-b_0=\mathbf1\{b_0=0,b_1=1\}-\mathbf1\{b_0=1,b_1=0\}.
\end{equation}
Consequently, on the same evaluation queries, correction rate minus harm rate equals the change in best-set hit rate. This hit-rate difference and the quality change measure distinct properties because the latter also accounts for the magnitude of improvements or losses between candidates.

\section{Experimental setup and evaluation metrics}
\label{toc:v33:C}
\label{app:evidence-protocols}
Evaluation scope and settings follow. Appendix~\ref{app:current-results} reports supplementary quality results.

\subsection{Candidate LLMs and baseline implementations}
\label{toc:v33:C2}
\label{app:candidate-inventory}
Table~\ref{tab:candidate-pools} lists the candidate LLM pools used in the experiments. These answer generators are distinct from the router algorithms and the frozen Qwen3-Embedding-0.6B encoder. The xRouteBench inventory is reproduced from the candidate inventory records. The five evaluated domains use the same 18 candidates. RouterBench's model-size fields are unspecified. Monetary comparisons use realized per-response costs, not the adapter's placeholder input/output coefficients as token prices.

\begin{table}[!t]
\centering\maintablecaption\footnotesize\setlength{\tabcolsep}{2pt}
\caption{Candidate LLM pools. The five xRouteBench datasets share an 18-candidate pool. RouterBench uses 11 candidates. Identifiers retain the evaluated model versions.}
\label{tab:candidate-pools}
\label{tab:routerbench-candidates}
\begin{tabular}{@{}>{\raggedright\arraybackslash}p{0.47\linewidth}@{\hspace{0.04\linewidth}}>{\raggedright\arraybackslash}p{0.47\linewidth}@{}}
\toprule
\multicolumn{2}{@{}l}{\textbf{xRouteBench with 18 candidates}} \\
\midrule
\textsf{cogito-\allowbreak{}v2-\allowbreak{}1-\allowbreak{}671b} & \textsf{llama-\allowbreak{}3.3-\allowbreak{}70b-\allowbreak{}instruct-\allowbreak{}turbo} \\
\textsf{mixtral-\allowbreak{}8x7b-\allowbreak{}instruct-\allowbreak{}v0.1} & \textsf{deepseek-\allowbreak{}v3.1} \\
\textsf{llama-\allowbreak{}4-\allowbreak{}maverick} & \textsf{qwen2.5-\allowbreak{}7b-\allowbreak{}instruct} \\
\textsf{gemma-\allowbreak{}2-\allowbreak{}9b-\allowbreak{}it} & \textsf{llama3-\allowbreak{}70b-\allowbreak{}instruct} \\
\textsf{qwen2.5-\allowbreak{}7b-\allowbreak{}instruct-\allowbreak{}turbo} & \textsf{gpt-\allowbreak{}oss-\allowbreak{}120b} \\
\textsf{mistral-\allowbreak{}7b-\allowbreak{}instruct-\allowbreak{}v0.3} & \textsf{qwen3-\allowbreak{}coder-\allowbreak{}next} \\
\textsf{gpt-\allowbreak{}oss-\allowbreak{}20b} & \textsf{mistral-\allowbreak{}small-\allowbreak{}3-\allowbreak{}24b-\allowbreak{}instruct} \\
\textsf{qwen3-\allowbreak{}next-\allowbreak{}80b-\allowbreak{}a3b-\allowbreak{}instruct} & \textsf{llama-\allowbreak{}3-\allowbreak{}8b-\allowbreak{}instruct-\allowbreak{}lite} \\
\textsf{mixtral-\allowbreak{}8x22b-\allowbreak{}instruct-\allowbreak{}v0.1} & \textsf{rnj-\allowbreak{}1-\allowbreak{}instruct} \\
\midrule
\multicolumn{2}{@{}l}{\textbf{RouterBench with 11 candidates}} \\
\midrule
\textsf{WizardLM/\allowbreak{}WizardLM-\allowbreak{}13B-\allowbreak{}V1.2} & \textsf{gpt-\allowbreak{}3.5-\allowbreak{}turbo-\allowbreak{}1106} \\
\textsf{mistralai/\allowbreak{}mistral-\allowbreak{}7b-\allowbreak{}chat} & \textsf{claude-\allowbreak{}instant-\allowbreak{}v1} \\
\textsf{gpt-\allowbreak{}4-\allowbreak{}1106-\allowbreak{}preview} & \textsf{mistralai/\allowbreak{}mixtral-\allowbreak{}8x7b-\allowbreak{}chat} \\
\textsf{claude-\allowbreak{}v1} & \textsf{meta/\allowbreak{}code-\allowbreak{}llama-\allowbreak{}instruct-\allowbreak{}34b-\allowbreak{}chat} \\
\textsf{zero-\allowbreak{}one-\allowbreak{}ai/\allowbreak{}Yi-\allowbreak{}34B-\allowbreak{}Chat} & \textsf{claude-\allowbreak{}v2} \\
\textsf{meta/\allowbreak{}llama-\allowbreak{}2-\allowbreak{}70b-\allowbreak{}chat} &  \\
\bottomrule
\end{tabular}

\end{table}

For xRouteBench, each model description is a fixed natural-language record containing the model name, provider or family, stated scale or architecture when available, a short capability description, and the recorded input/output prices. The same 18 strings are reused across the five evaluated domains. For RouterBench, the source pool supplies only model identifiers, so the 11 identifier strings themselves are encoded. No response text, validation quality, or test outcome is included in a description. The candidate descriptions are fixed before training.

\label{app:baseline-provenance}
Table~\ref{tab:baseline-provenance} distinguishes routing-method precedents from the implementations evaluated here. All external baselines use their method-specific LLMRouter modules and released configuration templates \cite{feng2026llmrouter}, rather than a shared generic configuration. Because these methods use different estimators, objectives, and optimization dynamics, a common inner recipe would change their prescribed operation rather than merely standardize evaluation. We therefore retain each router's representation, objective, optimizer, validation or other model-selection procedure specified by its implementation, and stopping behavior. Adapting a configuration changes only its data and candidate-pool references and mechanically required dimensions. Configurations are fixed before test evaluation, and no baseline hyperparameter is selected from test quality. Routers share the outer queries, candidate pool, and metrics.
\begin{table*}[!t]
\centering\footnotesize\setlength{\tabcolsep}{3pt}
\caption{Provenance of every evaluated router. External methods use their released method-specific LLMRouter configurations. \approach{} is introduced in this work.}
\label{tab:baseline-provenance}
\begin{tabular*}{\textwidth}{@{}>{\raggedright\arraybackslash}p{0.18\textwidth}@{\extracolsep{\fill}}>{\raggedright\arraybackslash}p{0.30\textwidth}>{\raggedright\arraybackslash}p{0.46\textwidth}@{}}
\toprule
Router & Routing precedent or source & Evaluated implementation \\
\midrule
kNNRouter & \cite{shnitzer2023routing}, FusionFactory \cite{feng2026fusionfactory} & Nearest-neighbor classification of Semantic Embeddings into model labels. \\
SVMRouter & FusionFactory \cite{feng2026fusionfactory} & Support-vector classification of Semantic Embeddings into model labels. \\
MLPRouter & FusionFactory \cite{feng2026fusionfactory} & Feed-forward neural classifier over candidate-model labels. \\
MFRouter & RouteLLM \cite{ong2025routellm} & LLMRouter's matrix-factorization router with its method-specific training configuration. \\
EloRouter & Bradley--Terry \cite{bradley1952rank}, RouteLLM ranking precedent \cite{ong2025routellm} & Global pairwise logistic ratings with an Elo scale. The highest-rated candidate is selected for every query. \\
Hybrid-LLM & \cite{ding2024hybrid} & LLMRouter's quality-aware small/large-model selector. \\
RouterDC & \cite{chen2024routerdc} & Dual-contrastive query--model and query--query learning. \\
GraphRouter & \cite{feng2025graphrouter} & Heterogeneous task/query/model graph scoring. \\
CausalLM & RouteLLM \cite{ong2025routellm} & A causal LM generates a model name from the query and candidate list. \\
Smallest-LLM, Largest-LLM & Fixed-selection controls in GraphRouter \cite{feng2025graphrouter} & Query-independent choices using the framework's candidate-size metadata. \\
\approach{} & This work & Learned candidate identities and query-gated descriptions. \\
\bottomrule
\end{tabular*}
\end{table*}

LLMRouter's kNN/SVM/MLP documentation points to FusionFactory's query-level routing comparisons. An earlier nearest-neighbor routing formulation learns per-model correctness predictors \cite{shnitzer2023routing}. Our evaluated kNN module instead predicts a candidate-model label. RouteLLM's similarity-weighted Bradley--Terry router recomputes query-dependent ratings, whereas the evaluated EloRouter fits global ratings once. RouteLLM's causal classifier predicts comparison labels. LLMRouter's CausalLM predicts candidate names. EloRouter is not RouteLLM's similarity-weighted router, and CausalLM does not reproduce its original label space or backbone.

\subsection{Training configuration}
\label{toc:v33:C3}
\label{app:training-configuration}
\paragraph{Frozen feature extraction.}
\looseness=-1 We load Qwen3-Embedding-0.6B with \texttt{AutoModel} and read its \texttt{last\_hidden\_state} output after the complete 28-layer forward pass. For each query or candidate description, we select the last token with a nonzero attention mask and apply $\ell_2$ normalization to its 1,024-dimensional state. Inputs use left padding and truncation to 512 tokens. The backbone remains frozen, and its pooled query states are cached as Cognitive Embeddings for router training. No autoregressive decoding or language-model output head is used. Learned projections map these states to the 128-dimensional matching space.

\begin{table}[!t]
\centering\footnotesize\setlength{\tabcolsep}{3pt}
\caption{Hyperparameters and preprocessing for the final router on the five-domain xRouteBench subset and RouterBench. Each xRouteBench domain has a separately trained head. The original standalone ablation uses its own cached features and the configuration in Appendix~\ref{app:standalone-five-config}. The fixed-epoch target controls have a separate training budget.}
\label{tab:hparams}
\begin{tabular}{@{}>{\raggedright\arraybackslash}p{0.46\linewidth}>{\raggedright\arraybackslash}p{\dimexpr0.54\linewidth-6pt\relax}@{}}
\toprule
Setting & Value \\
\midrule
\multicolumn{2}{l}{\textit{Frozen representations}} \\
Encoder & Qwen3-Embedding-0.6B \\
Encoder updates & None (frozen) \\
Query / description dimension & 1024 \\
Maximum encoder input length & 512 tokens \\
Padding / pooling & Left / last non-padding token \\
Feature precision / normalization & Float32 / unit Euclidean norm \\
\midrule
\multicolumn{2}{l}{\textit{Matching head and supervision}} \\
Matching dimension & 128 \\
Candidate count (xRouteBench / RouterBench) & 18 / 11 \\
Candidate representation & Learned identity + gated description \\
Description coefficient & 1 \\
Supervision & Tied-best versus strict-loser pairs \\
Pair loss & Weighted binary logistic loss \\
\midrule
\multicolumn{2}{l}{\textit{Optimization and checkpoint selection}} \\
Optimizer & Adam \\
Learning rate & $10^{-3}$ \\
Batch size & 64 preference pairs \\
Maximum training budget & 20 epochs \\
Validation fraction & $10.00\%$ \\
Validation split & Frozen query-text groups \\
Split seed & 42 \\
Checkpoint criterion & Minimum validation pair loss \\
Early stopping patience & 3 epochs \\
Minimum validation-loss improvement & $10^{-4}$ \\
Training repetitions & Multiple random seeds \\
\bottomrule
\end{tabular}
\end{table}

An epoch is one traversal of the stored pair list. Training shuffles that list with a generator seeded by the run identifier. Within a batch, binary logistic losses are multiplied by the stored pair weights and divided by their sum.

\paragraph{Response rows and pair weights.}
The candidate-set notation in Section~\ref{sec:method} assumes one quality per query--candidate pair. At record level, let $\mathcal R_q$ be the response rows of a grouped request, and let $\mathcal R_q^+$ and $\mathcal R_q^-$ contain all maximum-quality rows and all strictly lower-quality rows, respectively. The implemented pair list retains $\mathcal R_q^+\times\mathcal R_q^-$ with weight $1/(|\mathcal R_q^+||\mathcal R_q^-|)$ per row pair. Repeated rows retain their multiplicity, and each informative group still has total weight one. Exact recorded equality defines ties. The quality-first target uses no price-based tie break. Query-text groups stay within a single fitting or validation partition.

\paragraph{Cached computation and candidate requirements.}
For the head in Section~\ref{sec:method}, the trainable quantities are the two $H\times D$ projections, $M$ identity vectors of dimension $H$, two vectors of dimension $H$, and the scalar gate bias. Their storage is $O(DH+MH)$. With parameters fixed, projecting all descriptions once takes $O(MDH)$ operations and stores $O(MH)$ projected features. Each subsequent encoded query needs $O(DH)$ query projection work and $O(MH)$ work to combine, normalize, and score candidates.

A new candidate needs an identity representation as well as a description. Setting its identity to zero does not reproduce the trained representation. If $\lambda g>0$ and $\lambda g\|c_m\|_2>\epsilon$, then
\[
\operatorname{Norm}(\lambda g c_m)=c_m/\|c_m\|_2,
\]
so the gate's positive scale cancels. This equality applies above the normalization floor. Zero descriptions and smaller norms use the floored formula. Candidate admission therefore calls for updating the learned representation rather than assuming that description encoding alone supplies an equivalent learned candidate representation.

\subsection{Benchmark protocols and quality aggregation}
\label{toc:v33:C4}
\label{app:quality-protocol}
For evaluation query $q_i$ in domain $d$, let $y_{di,m}$ be the recorded task score of candidate $m$, after the archive's response aggregation, and let $\pi_d(q_i)$ be the router's choice. We retain the task's recorded $[0,1]$ score. It need not be binary accuracy. Let $N_{\mathrm{dom}}$ be the number of domains and $n_d$ the number of query positions in domain $d$. Then
\begin{equation}
\begin{aligned}
 Q_d&=\frac{1}{n_d}\sum_{i=1}^{n_d}y_{di,\pi_d(q_i)},\\
 Q_{\mathrm{macro}}&=\frac{1}{N_{\mathrm{dom}}}\sum_{d=1}^{N_{\mathrm{dom}}} Q_d,\\
 C_{\mathrm{query}}&=\frac{\sum_d\sum_i c(q_i,\pi_d(q_i))}{\sum_d n_d}.
\end{aligned}
\end{equation}
The five-domain evaluation uses $N_{\mathrm{dom}}=5$. The symbol $D$ remains reserved for the embedding dimension. Full RouterBench averages all 7,299 queries directly. These follow the respective benchmark score records \cite{feng2026llmrouter,hu2024routerbench}. The task-specific training and aggregation conventions are specified here. A difference of $\Delta Q$ is $100\Delta Q$ percentage points, not a relative percentage increase. Monetary cost per 1,000 requests is $1000C_{\mathrm{query}}$.

Full RouterBench uses a cleaned split with 29,194 training and 7,299 test queries and 11 candidates. The Qwen features use left padding, last-nonpadding-token pooling, float32, maximum sequence length 512, and normalization. Candidate strings in this RouterBench run are model names.

\subsection{Candidate-call cost metrics}
\label{toc:v33:C5}
\label{app:cost}
\label{app:cost-metrics}
For xRouteBench, the selected model $m$'s response price is computed from recorded token counts.
\begin{equation}
 c(q,m)=\frac{n_{\mathrm{in}}(q,m)p_{\mathrm{in}}(m)+n_{\mathrm{out}}(q,m)p_{\mathrm{out}}(m)}{10^6},
\end{equation}
where token prices are in USD per million tokens. Observed test token counts appear only in retrospective price calculation. RouterBench instead supplies a recorded \texttt{total\_cost} for each response. Its adapter encodes this cost in integer micro-USD through the shared token-count fields with a unit output-price coefficient. Those fields are cost surrogates, not observed token counts or vendor prices. The reconstructed cost differs from the nonnegative source value by at most $0.5\times10^{-6}$ USD per response due to rounding. The current RouterBench comparison replays each quality-first policy on the same 7,299 test queries and averages these stored costs for the selected candidates. These monetary figures exclude routing computation and do not impose a hard budget.

\subsection{Offline computational cost}
\label{app:compute-results}
\Cref{tab:routerbench-compute} reports recorded offline times and routing quality under each method's training procedure. Offline build includes fitting and method-specific preparation. Shared feature encoding is excluded. Quality uses the same 7,299 test queries as the main comparison.

\begin{table}[!t]
\centering\footnotesize\setlength{\tabcolsep}{3pt}
\caption{Recorded RouterBench training time, offline preparation time, and routing quality. \approach{} averages the same three runs for timing and quality. Fit time is included in offline-build time. Bold marks the highest quality.}
\label{tab:routerbench-compute}
\begin{tabular}{lrrr}
\toprule
Router & \shortstack{Fit (s)\\$\downarrow$} & \shortstack{Offline build (s)\\$\downarrow$} & \shortstack{Quality (\%)\\$\uparrow$} \\
\midrule
kNNRouter & 0.21 & 9.29 & 49.84 \\
SVMRouter & 5,995.99 & 6,005.21 & 47.98 \\
MLPRouter & 205.20 & 214.68 & 54.35 \\
CausalLM & 12,898.00 & 12,946.82 & 58.42 \\
EloRouter & 24.71 & 34.44 & 43.10 \\
RouterDC & 965.17 & 978.98 & 64.32 \\
GraphRouter & 428.87 & 478.21 & 65.12 \\
\approach{} & 380.92 & 502.57 & \textbf{78.20} \\
\bottomrule
\end{tabular}

\end{table}

\setlength{\dbltextfloatsep}{11pt plus 1pt minus 1pt}
\setlength{\dblfloatsep}{10pt plus 1pt minus 1pt}
\setlength{\textfloatsep}{11pt plus 1pt minus 1pt}
\setlength{\floatsep}{9pt plus 1pt minus 1pt}
\setlength{\intextsep}{9pt plus 1pt minus 1pt}
\section{Task-domain prestudy details}
\label{app:task-prestudy}
\label{toc:task-prestudy}
\paragraph{Data and representations.}
We reuse RouterBench checkpoint score exports on all 7,299 test queries. The original eight Semantic Embedding clusters were fitted on training Semantic Embeddings only. The case in \cref{fig:task-prestudy} includes every HellaSwag and MMLU Professional Accounting test query assigned to cluster 0, totaling 114 and 18 queries, respectively. These are recorded task types, not independent difficulty~annotations.

For kNN, SVM, and MLP we use fitted class-probability outputs. For MFRouter and \approach{} we use learned matching scores. All routers cover the same 11 candidates. Each candidate-output vector is centered and normalized to unit Euclidean norm with floor $10^{-12}$. Frozen query Semantic Embeddings are unchanged. PCA is fitted separately to each representation using all test members of the source cluster without task labels, and the fixed task groups are displayed afterward. Axes belong to different spaces. Coincident same-task points are aggregated without moving their coordinates, with marker area increasing with multiplicity.

The predictions returned by the kNN/SVM/MLP implementations match their benchmark routes on all 7,299 queries. SVM's probability argmax disagrees with the class returned by its prediction function on 132 queries, so quality is evaluated using the class returned by that function. The silhouette computed from SVM's decision-function outputs is 0.444 on this case. MLP pre-softmax logits give 0.076. This additional diagnostic also finds task structure in SVM outputs and weak separation in MLP outputs.

\paragraph{Exploratory selection and interpretation.}
The case comes from a post-hoc search of 1,147 within-cluster task-pair comparisons, requiring at least 15 queries per task. It was chosen through inspection of Semantic Embedding overlap and routing-output separation, rather than random sampling. The query IDs were fixed before the additional kNN/SVM/MLP exports, and no query was removed based on these methods' predictions. This selected case motivates candidate-relative representations. It cannot estimate their prevalence or establish the quality of the proposed router.

\begin{table}[!htbp]
\centering\footnotesize\setlength{\tabcolsep}{2pt}
\caption{Full-space silhouette and routing quality from the original implementations on both fixed exploratory cases. Silhouette diagnoses within-representation geometry. It is not a \mbox{routing-quality metric}.}
\label{tab:prestudy-current-both}
\begin{tabular}{lrrrr}
\toprule
 & \multicolumn{2}{c}{Accounting ($n=132$)} & \multicolumn{2}{c}{Security ($n=111$)} \\
Representation & Silhouette & Quality & Silhouette & Quality \\
\midrule
Semantic Embedding & 0.040 & -- & 0.038 & -- \\
kNNRouter & -0.017 & 43.94\% & 0.040 & 45.05\% \\
SVMRouter & 0.314 & 44.70\% & 0.405 & 49.55\% \\
MLPRouter & 0.064 & 53.03\% & 0.020 & 49.55\% \\
MFRouter & 0.135 & 43.94\% & 0.096 & 56.76\% \\
\approach{} & 0.583 & 86.36\% & 0.543 & 89.19\% \\
\bottomrule
\end{tabular}

\end{table}

The supplementary security case retains 86 HellaSwag and 25 MMLU Computer Security queries from a second fixed cluster. Both case memberships were fixed before replaying the current model. These case results do not provide an unbiased estimate of overall routing gains.

\subsection{Projection checks and source-cluster context}
\label{app:prestudy-projections}
We retain the same task groups under a fixed t-SNE projection (perplexity 30, PCA initialization, automatic learning rate, 1,000 iterations, and random state 42). Each projection uses the complete source-cluster test context without labels. Frozen Semantic Embeddings are first reduced to 50 PCA dimensions. Candidate-output vectors are used directly.

\begin{figure*}[!t]
\centering
\includegraphics[width=0.82\textwidth]{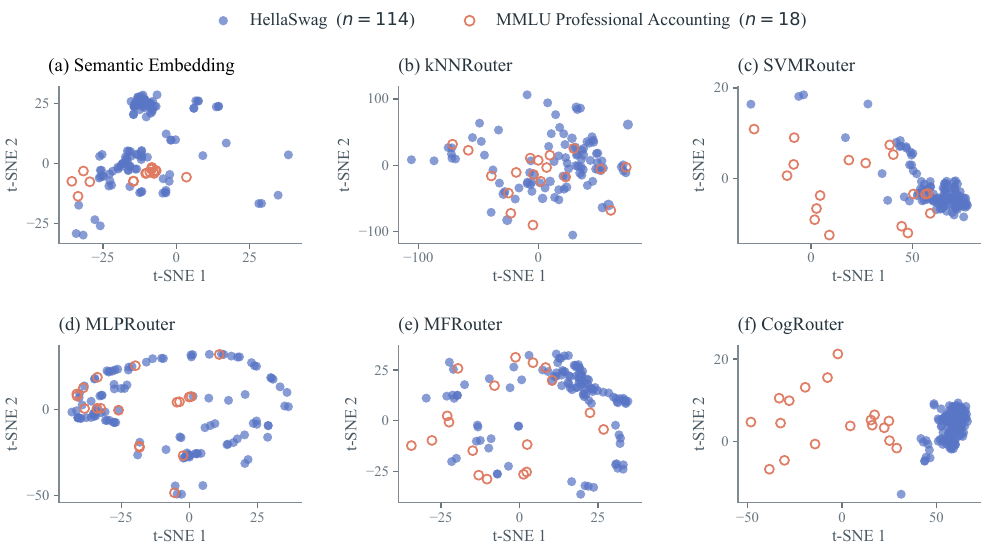}
\caption{Fixed t-SNE view of the same 114 HellaSwag and 18 Professional Accounting queries as Figure~\ref{fig:task-prestudy}. Each panel projects its own representation.}
\label{fig:prestudy-current-tsne}
\end{figure*}

\looseness=-1 The nonlinear projection exposes local structure that is less visible in PCA, including structure in the frozen Semantic Embeddings. Full-space silhouette in Table~\ref{tab:prestudy-current-both} provides a check independent of the two-dimensional layout. These views support examining how candidate-relative outputs reorganize requests, rather than treating visual gaps as calibrated distances or assuming that Semantic Embeddings contain no task information.

\begin{figure*}[!t]
\centering
\includegraphics[width=0.82\textwidth]{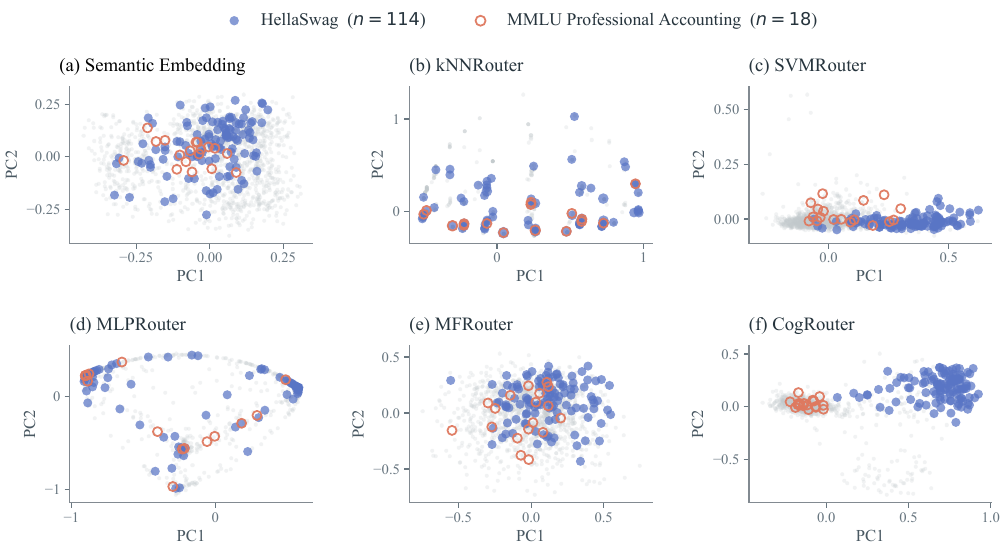}
\caption{Accounting-case PCA in complete source-cluster context. Gray points are the other test queries used to fit each projection. Colored points are the fixed task groups. The candidate-output panels include kNN, SVM, MLP, original MFRouter, and \approach{}.}
\label{fig:prestudy-current-context}
\end{figure*}
Figure~\ref{fig:prestudy-current-context} places the selected tasks within the surrounding query distribution. Each panel includes the same background query IDs, making the selected groups' position within that representation visible.

\subsection{Complementary task pair and routing decisions}
\begin{figure*}[!t]
\centering
\includegraphics[width=0.82\textwidth]{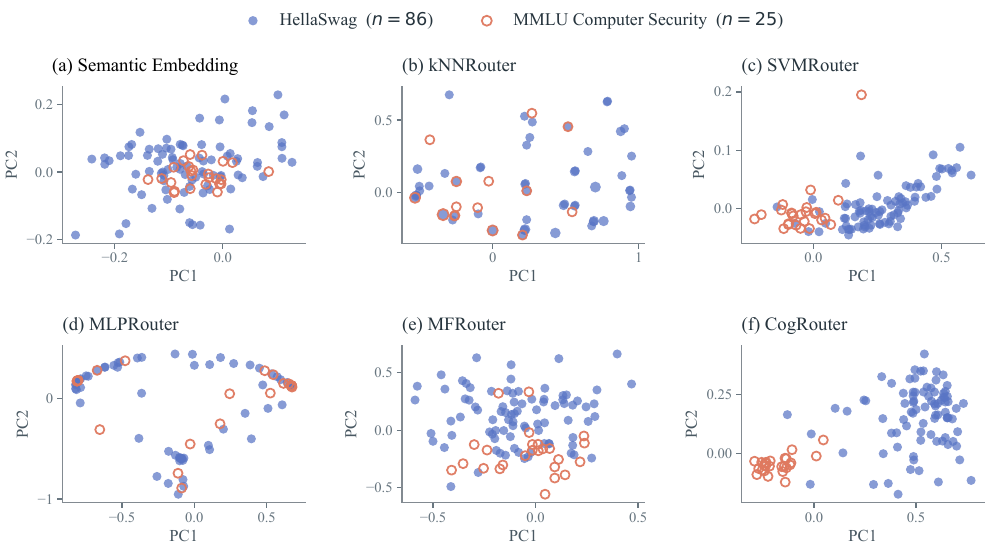}
\caption{\looseness=-1 PCA of the fixed 111-query security case. All six panels use identical query membership. Each projection is fitted on its complete source-cluster context.}
\label{fig:prestudy-current-security-pca}
\end{figure*}

The security case contains all 86 HellaSwag and 25 MMLU Computer Security queries in the second fixed cluster. Figure~\ref{fig:prestudy-current-security-pca} shows this case with the current model scores. The original Semantic Embeddings already contain some local task structure, so this case illustrates another change in representation rather than a second instance of complete semantic overlap.

\approach{} has full-space silhouette 0.543 and routing quality 89.19\% on this case in the displayed run. These results concern the fixed exploratory case. The benchmark comparisons evaluate overall routing performance.

\paragraph{From score geometry to selection.}
In the displayed run, \approach{} assigns every accounting and security query to GPT-4-1106-preview, while splitting the HellaSwag queries between that model and Yi-34B-Chat. Thus different task groups can occupy distinct regions of the full candidate-score space while sharing their highest-scoring model. The scatter plots describe the richer compatibility pattern before selection. The reported routing quality evaluates the resulting decisions. Neither observation alone attributes the change to a particular model component.

\section{Supplementary routing-quality results}
\label{app:quality-results}

\begin{figure*}[!t]
\centering
\includegraphics[width=0.9\textwidth]{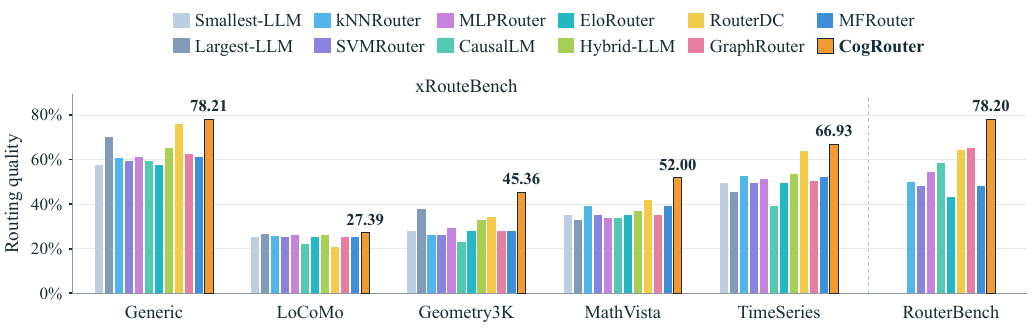}
\caption{Routing quality on five xRouteBench domains (4,331 requests in total) and full RouterBench (7,299 requests). Bars reproduce the main comparisons under each method's training protocol. Labels mark \approach{}. Methods without RouterBench results are omitted from that group.}
\label{fig:quality-overview}
\end{figure*}

\subsection{Five-domain comparison}
\begin{figure*}[!t]
\centering
\includegraphics[width=0.74\textwidth,trim={1.43bp 2.89bp 1.92bp 0.93bp},clip]{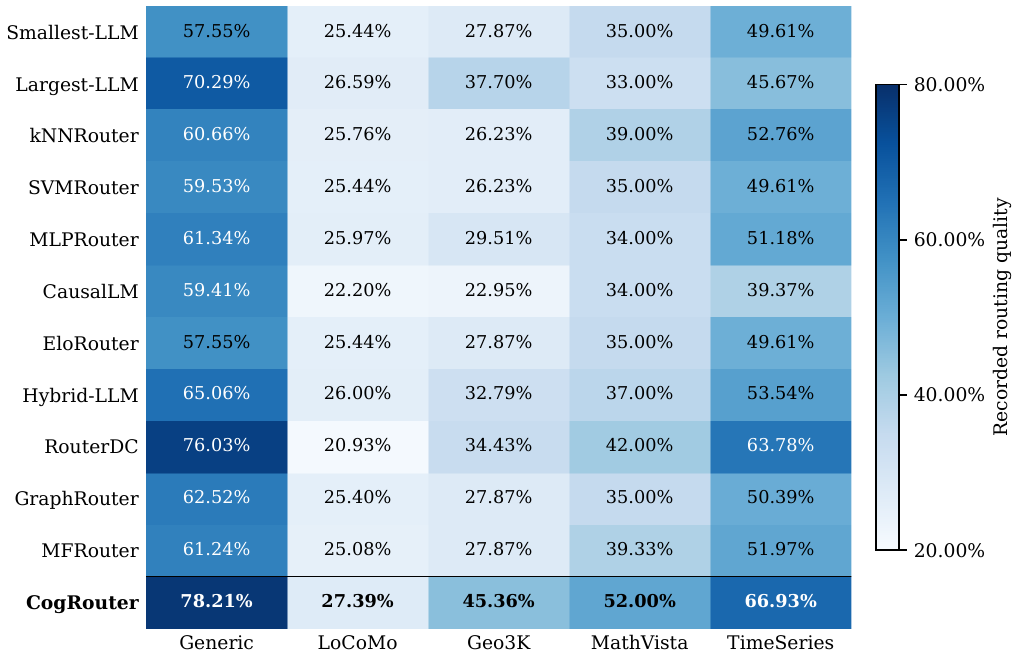}
\caption{Routing quality across the five xRouteBench datasets. Cells show recorded quality as percentages and use the same method results as the main comparison. The color scale is shared \mbox{across domains}.}
\label{fig:current-five-domain-quality}
\end{figure*}

\Cref{fig:current-five-domain-quality} summarizes the method comparison in \cref{tab:five-domain-quality} on the five xRouteBench datasets. The same absolute color scale is used for every domain. \approach{} has the highest displayed mean in each column, while the relative ordering of the baselines changes across domains.

\subsection{Complete RouterBench task breakdown}
\label{app:current-routerbench-tasks}
Table~\ref{tab:current-routerbench-all-tasks} reports all 85 original task labels, covering the same 7,299 queries as the overall comparison. \approach{} and MFRouter use the mean of their three training runs. MFRouter is the original baseline. Overall weights tasks by their query counts. kNN, SVM, MLP, MF, Elo, DC, Graph, and Causal abbreviate the corresponding routers in the main comparison. These are task-level evaluations of the full-benchmark routers, with no task-specific retraining.

\begin{table*}[!t]
\centering\footnotesize\renewcommand{\arraystretch}{0.95}
\setlength{\tabcolsep}{1.5pt}
\caption{Full RouterBench quality by original task label. \approach{} and MFRouter average three training runs. Other methods use the evaluated baseline checkpoints. Each task averages its own queries. Bold marks the best displayed value, including ties.}
\label{tab:current-routerbench-all-tasks}
\begin{tabular*}{\textwidth}{@{}>{\raggedright\arraybackslash}p{0.33\textwidth}@{\extracolsep{\fill}}rrrrrrrrrr@{}}
\toprule
Task label & $n$ & kNN & SVM & MLP & MF & Elo & DC & Graph & \approach{} & Causal \\
\midrule
Chinese\_\allowbreak{}character\_\allowbreak{}riddles & 23 & 0.00\% & 0.00\% & 0.00\% & 0.00\% & 0.00\% & 0.00\% & 0.00\% & \textbf{8.70\%} & 0.00\% \\
abstract2title & 39 & \textbf{100.00\%} & \textbf{100.00\%} & \textbf{100.00\%} & \textbf{100.00\%} & \textbf{100.00\%} & \textbf{100.00\%} & \textbf{100.00\%} & \textbf{100.00\%} & \textbf{100.00\%} \\
accounting\_\allowbreak{}audit & 5 & 60.00\% & 60.00\% & 80.00\% & 60.00\% & 60.00\% & 0.00\% & 40.00\% & \textbf{100.00\%} & 80.00\% \\
arc-\allowbreak{}challenge & 320 & 61.25\% & 57.81\% & 70.00\% & 59.27\% & 57.81\% & 72.19\% & 85.31\% & \textbf{97.19\%} & 69.06\% \\
bias\_\allowbreak{}detection & 60 & 26.67\% & 20.00\% & 21.67\% & 21.67\% & 20.00\% & 18.33\% & 5.00\% & \textbf{35.00\%} & 20.00\% \\
chinese-\allowbreak{}lantern-\allowbreak{}riddles & 1 & \textbf{0.00\%} & \textbf{0.00\%} & \textbf{0.00\%} & \textbf{0.00\%} & \textbf{0.00\%} & \textbf{0.00\%} & \textbf{0.00\%} & \textbf{0.00\%} & \textbf{0.00\%} \\
chinese-\allowbreak{}remainder-\allowbreak{}theorem & 2 & \textbf{0.00\%} & \textbf{0.00\%} & \textbf{0.00\%} & \textbf{0.00\%} & \textbf{0.00\%} & \textbf{0.00\%} & \textbf{0.00\%} & \textbf{0.00\%} & \textbf{0.00\%} \\
chinese\_\allowbreak{}ancient\_\allowbreak{}masterpieces\_\allowbreak{}dynasty & 4 & 25.00\% & 0.00\% & 0.00\% & 0.00\% & 0.00\% & 0.00\% & \textbf{75.00\%} & 25.00\% & 0.00\% \\
chinese\_\allowbreak{}ancient\_\allowbreak{}poetry & 3 & 0.00\% & 0.00\% & 0.00\% & 22.22\% & 0.00\% & 0.00\% & \textbf{33.33\%} & 0.00\% & 0.00\% \\
chinese\_\allowbreak{}chu\_\allowbreak{}ci & 3 & \textbf{0.00\%} & \textbf{0.00\%} & \textbf{0.00\%} & \textbf{0.00\%} & \textbf{0.00\%} & \textbf{0.00\%} & \textbf{0.00\%} & \textbf{0.00\%} & \textbf{0.00\%} \\
chinese\_\allowbreak{}famous\_\allowbreak{}novel & 5 & 0.00\% & 0.00\% & 0.00\% & 20.00\% & 0.00\% & 0.00\% & 0.00\% & \textbf{40.00\%} & 0.00\% \\
chinese\_\allowbreak{}hard\_\allowbreak{}translations & 5 & 20.00\% & \textbf{40.00\%} & \textbf{40.00\%} & 20.00\% & \textbf{40.00\%} & 0.00\% & 0.00\% & 0.00\% & \textbf{40.00\%} \\
chinese\_\allowbreak{}homonym & 6 & \textbf{33.33\%} & 16.67\% & 0.00\% & 22.22\% & 16.67\% & 0.00\% & 16.67\% & \textbf{33.33\%} & \textbf{33.33\%} \\
chinese\_\allowbreak{}idioms & 5 & 25.00\% & 25.00\% & 25.00\% & 25.00\% & 25.00\% & \textbf{45.00\%} & \textbf{45.00\%} & \textbf{45.00\%} & 25.00\% \\
chinese\_\allowbreak{}modern\_\allowbreak{}poem\_\allowbreak{}identification & 3 & 0.00\% & 0.00\% & \textbf{33.33\%} & 0.00\% & 0.00\% & 0.00\% & 0.00\% & \textbf{33.33\%} & 0.00\% \\
chinese\_\allowbreak{}poem & 3 & \textbf{33.33\%} & 0.00\% & 0.00\% & 0.00\% & 0.00\% & 0.00\% & 0.00\% & \textbf{33.33\%} & 0.00\% \\
chinese\_\allowbreak{}shi\_\allowbreak{}jing & 11 & 9.09\% & 9.09\% & 18.18\% & 9.09\% & 9.09\% & 0.00\% & 9.09\% & \textbf{36.36\%} & 9.09\% \\
chinese\_\allowbreak{}song\_\allowbreak{}ci & 3 & \textbf{66.67\%} & 0.00\% & 33.33\% & 0.00\% & 0.00\% & 0.00\% & 0.00\% & \textbf{66.67\%} & 0.00\% \\
chinese\_\allowbreak{}tang\_\allowbreak{}poetries & 7 & 0.00\% & 0.00\% & 0.00\% & 0.00\% & 0.00\% & 0.00\% & 0.00\% & \textbf{14.29\%} & 0.00\% \\
chinese\_\allowbreak{}zodiac & 75 & 37.33\% & 32.00\% & 36.00\% & 23.11\% & 8.00\% & 5.33\% & 32.00\% & \textbf{66.67\%} & 26.67\% \\
consensus\_\allowbreak{}summary & 63 & 66.27\% & 67.06\% & 70.63\% & 67.46\% & 64.68\% & \textbf{73.41\%} & 67.06\% & 66.53\% & 65.48\% \\
grade-\allowbreak{}school-\allowbreak{}math & 1468 & 55.48\% & 54.05\% & 60.58\% & 53.69\% & 52.06\% & 66.23\% & 55.23\% & \textbf{66.58\%} & 59.52\% \\
\bottomrule
\end{tabular*}
\end{table*}

\begin{table*}[!t]
\centering\footnotesize\renewcommand{\arraystretch}{0.95}
\setlength{\tabcolsep}{1.5pt}
\addtocounter{table}{-1}
\caption{Full RouterBench quality by original task label (continued).}
\begin{tabular*}{\textwidth}{@{}>{\raggedright\arraybackslash}p{0.33\textwidth}@{\extracolsep{\fill}}rrrrrrrrrr@{}}
\toprule
Task label & $n$ & kNN & SVM & MLP & MF & Elo & DC & Graph & \approach{} & Causal \\
\midrule
hellaswag & 2033 & 45.70\% & 48.55\% & 48.79\% & 45.89\% & 33.25\% & 50.91\% & 73.88\% & \textbf{84.29\%} & 63.85\% \\
mbpp & 89 & 37.08\% & 30.34\% & 47.19\% & 34.83\% & 30.34\% & 28.09\% & 33.71\% & \textbf{63.30\%} & 35.96\% \\
mmlu-\allowbreak{}abstract-\allowbreak{}algebra & 16 & \textbf{37.50\%} & 25.00\% & 31.25\% & 29.17\% & 25.00\% & \textbf{37.50\%} & 31.25\% & \textbf{37.50\%} & 31.25\% \\
mmlu-\allowbreak{}anatomy & 28 & 50.00\% & 39.29\% & 57.14\% & 44.05\% & 39.29\% & \textbf{78.57\%} & 75.00\% & \textbf{78.57\%} & 53.57\% \\
mmlu-\allowbreak{}astronomy & 36 & 52.78\% & 41.67\% & 47.22\% & 50.93\% & 41.67\% & \textbf{88.89\%} & 69.44\% & \textbf{88.89\%} & 61.11\% \\
mmlu-\allowbreak{}business-\allowbreak{}ethics & 24 & 58.33\% & 58.33\% & 66.67\% & 58.33\% & 58.33\% & \textbf{95.83\%} & 91.67\% & \textbf{95.83\%} & 58.33\% \\
mmlu-\allowbreak{}clinical-\allowbreak{}knowledge & 46 & 54.35\% & 54.35\% & 65.22\% & 56.52\% & 56.52\% & \textbf{89.13\%} & 76.09\% & \textbf{89.13\%} & 65.22\% \\
mmlu-\allowbreak{}college-\allowbreak{}biology & 30 & 46.67\% & 46.67\% & 60.00\% & 46.67\% & 46.67\% & \textbf{90.00\%} & 73.33\% & \textbf{90.00\%} & 53.33\% \\
mmlu-\allowbreak{}college-\allowbreak{}chemistry & 19 & \textbf{36.84\%} & \textbf{36.84\%} & 26.32\% & \textbf{36.84\%} & \textbf{36.84\%} & \textbf{36.84\%} & 31.58\% & \textbf{36.84\%} & \textbf{36.84\%} \\
mmlu-\allowbreak{}college-\allowbreak{}computer-\allowbreak{}science & 26 & 30.77\% & 26.92\% & 69.23\% & 23.08\% & 26.92\% & \textbf{76.92\%} & 50.00\% & \textbf{76.92\%} & 53.85\% \\
mmlu-\allowbreak{}college-\allowbreak{}mathematics & 15 & 26.67\% & 13.33\% & 40.00\% & 31.11\% & 20.00\% & \textbf{66.67\%} & 33.33\% & \textbf{66.67\%} & 46.67\% \\
mmlu-\allowbreak{}college-\allowbreak{}medicine & 44 & 40.91\% & 40.91\% & 54.55\% & 49.24\% & 38.64\% & 79.55\% & 70.45\% & \textbf{81.82\%} & 63.64\% \\
mmlu-\allowbreak{}college-\allowbreak{}physics & 12 & 25.00\% & 25.00\% & 41.67\% & 30.56\% & 25.00\% & 50.00\% & 33.33\% & 50.00\% & \textbf{58.33\%} \\
mmlu-\allowbreak{}computer-\allowbreak{}security & 27 & 55.56\% & 59.26\% & 66.67\% & 66.67\% & 59.26\% & \textbf{81.48\%} & 77.78\% & \textbf{81.48\%} & 62.96\% \\
mmlu-\allowbreak{}conceptual-\allowbreak{}physics & 49 & 36.73\% & 30.61\% & 46.94\% & 34.69\% & 30.61\% & \textbf{73.47\%} & 65.31\% & \textbf{73.47\%} & 51.02\% \\
mmlu-\allowbreak{}econometrics & 24 & 41.67\% & 33.33\% & 45.83\% & 31.94\% & 37.50\% & \textbf{70.83\%} & 41.67\% & \textbf{70.83\%} & 33.33\% \\
mmlu-\allowbreak{}electrical-\allowbreak{}engineering & 27 & 59.26\% & 48.15\% & 59.26\% & 53.09\% & 48.15\% & \textbf{70.37\%} & 66.67\% & \textbf{70.37\%} & \textbf{70.37\%} \\
mmlu-\allowbreak{}elementary-\allowbreak{}mathematics & 79 & 27.85\% & 22.78\% & 43.04\% & 32.91\% & 25.32\% & \textbf{67.09\%} & 43.04\% & \textbf{67.09\%} & 41.77\% \\
mmlu-\allowbreak{}formal-\allowbreak{}logic & 28 & 42.86\% & 42.86\% & 46.43\% & 46.43\% & 46.43\% & \textbf{64.29\%} & 50.00\% & \textbf{64.29\%} & 53.57\% \\
mmlu-\allowbreak{}global-\allowbreak{}facts & 14 & 42.86\% & 42.86\% & \textbf{50.00\%} & 42.86\% & 42.86\% & 35.71\% & \textbf{50.00\%} & 35.71\% & \textbf{50.00\%} \\
mmlu-\allowbreak{}high-\allowbreak{}school-\allowbreak{}biology & 67 & 56.72\% & 55.22\% & 58.21\% & 56.72\% & 55.22\% & \textbf{94.03\%} & 77.61\% & \textbf{94.03\%} & 67.16\% \\
mmlu-\allowbreak{}high-\allowbreak{}school-\allowbreak{}chemistry & 48 & 37.50\% & 18.75\% & 45.83\% & 25.00\% & 20.83\% & \textbf{68.75\%} & 41.67\% & \textbf{68.75\%} & 43.75\% \\
\bottomrule
\end{tabular*}
\end{table*}

\begin{table*}[!t]
\centering\footnotesize\renewcommand{\arraystretch}{0.95}
\setlength{\tabcolsep}{1.5pt}
\addtocounter{table}{-1}
\caption{Full RouterBench quality by original task label (continued).}
\begin{tabular*}{\textwidth}{@{}>{\raggedright\arraybackslash}p{0.33\textwidth}@{\extracolsep{\fill}}rrrrrrrrrr@{}}
\toprule
Task label & $n$ & kNN & SVM & MLP & MF & Elo & DC & Graph & \approach{} & Causal \\
\midrule
mmlu-\allowbreak{}high-\allowbreak{}school-\allowbreak{}computer-\allowbreak{}science & 20 & 50.00\% & 45.00\% & 55.00\% & 55.00\% & 55.00\% & \textbf{90.00\%} & 75.00\% & \textbf{90.00\%} & 65.00\% \\
mmlu-\allowbreak{}high-\allowbreak{}school-\allowbreak{}european-\allowbreak{}history & 33 & 66.67\% & 66.67\% & 69.70\% & 70.71\% & 66.67\% & 57.58\% & \textbf{90.91\%} & \textbf{90.91\%} & 78.79\% \\
mmlu-\allowbreak{}high-\allowbreak{}school-\allowbreak{}geography & 45 & 68.89\% & 62.22\% & 77.78\% & 61.48\% & 62.22\% & \textbf{93.33\%} & 71.11\% & \textbf{93.33\%} & 75.56\% \\
mmlu-\allowbreak{}high-\allowbreak{}school-\allowbreak{}government-\allowbreak{}and-\allowbreak{}politics & 36 & 63.89\% & 55.56\% & 69.44\% & 60.19\% & 55.56\% & \textbf{97.22\%} & 86.11\% & \textbf{97.22\%} & 66.67\% \\
mmlu-\allowbreak{}high-\allowbreak{}school-\allowbreak{}macroeconomics & 69 & 40.58\% & 36.23\% & 49.28\% & 34.30\% & 36.23\% & \textbf{89.86\%} & 62.32\% & \textbf{89.86\%} & 49.28\% \\
mmlu-\allowbreak{}high-\allowbreak{}school-\allowbreak{}mathematics & 48 & 29.17\% & 29.17\% & 29.17\% & 30.56\% & 29.17\% & \textbf{41.67\%} & 20.83\% & \textbf{41.67\%} & 31.25\% \\
mmlu-\allowbreak{}high-\allowbreak{}school-\allowbreak{}microeconomics & 33 & 54.55\% & 48.48\% & 54.55\% & 53.54\% & 45.45\% & \textbf{93.94\%} & 69.70\% & \textbf{93.94\%} & 57.58\% \\
mmlu-\allowbreak{}high-\allowbreak{}school-\allowbreak{}physics & 36 & 36.11\% & 22.22\% & 33.33\% & 27.78\% & 22.22\% & \textbf{55.56\%} & 27.78\% & \textbf{55.56\%} & 27.78\% \\
mmlu-\allowbreak{}high-\allowbreak{}school-\allowbreak{}psychology & 102 & 65.69\% & 61.76\% & 72.55\% & 62.09\% & 61.76\% & \textbf{97.06\%} & 90.20\% & \textbf{97.06\%} & 68.63\% \\
mmlu-\allowbreak{}high-\allowbreak{}school-\allowbreak{}statistics & 47 & 25.53\% & 17.02\% & 25.53\% & 26.95\% & 19.15\% & \textbf{76.60\%} & 51.06\% & 75.89\% & 40.43\% \\
mmlu-\allowbreak{}high-\allowbreak{}school-\allowbreak{}us-\allowbreak{}history & 45 & 73.33\% & 62.22\% & 71.11\% & 68.89\% & 64.44\% & 82.22\% & 88.89\% & \textbf{97.78\%} & 77.78\% \\
mmlu-\allowbreak{}high-\allowbreak{}school-\allowbreak{}world-\allowbreak{}history & 46 & 56.52\% & 52.17\% & 67.39\% & 54.35\% & 52.17\% & 69.57\% & 84.78\% & \textbf{86.96\%} & 78.26\% \\
mmlu-\allowbreak{}human-\allowbreak{}aging & 48 & 56.25\% & 50.00\% & 56.25\% & 52.08\% & 50.00\% & \textbf{83.33\%} & 75.00\% & \textbf{83.33\%} & 52.08\% \\
mmlu-\allowbreak{}human-\allowbreak{}sexuality & 23 & 60.87\% & 56.52\% & 60.87\% & 56.52\% & 56.52\% & \textbf{86.96\%} & \textbf{86.96\%} & \textbf{86.96\%} & 60.87\% \\
mmlu-\allowbreak{}international-\allowbreak{}law & 20 & 80.00\% & 80.00\% & 80.00\% & 80.00\% & 80.00\% & \textbf{90.00\%} & \textbf{90.00\%} & \textbf{90.00\%} & \textbf{90.00\%} \\
mmlu-\allowbreak{}jurisprudence & 22 & 59.09\% & 59.09\% & 59.09\% & 59.09\% & 59.09\% & \textbf{81.82\%} & 77.27\% & \textbf{81.82\%} & 72.73\% \\
mmlu-\allowbreak{}logical-\allowbreak{}fallacies & 50 & 52.00\% & 48.00\% & 62.00\% & 46.67\% & 48.00\% & \textbf{94.00\%} & 78.00\% & \textbf{94.00\%} & 60.00\% \\
mmlu-\allowbreak{}machine-\allowbreak{}learning & 18 & 44.44\% & 33.33\% & 50.00\% & 38.89\% & 33.33\% & \textbf{77.78\%} & 66.67\% & \textbf{77.78\%} & 55.56\% \\
mmlu-\allowbreak{}management & 19 & 63.16\% & 57.89\% & 63.16\% & 63.16\% & 57.89\% & \textbf{89.47\%} & 84.21\% & \textbf{89.47\%} & 52.63\% \\
mmlu-\allowbreak{}marketing & 43 & 62.79\% & 65.12\% & 76.74\% & 65.12\% & 65.12\% & \textbf{97.67\%} & 88.37\% & \textbf{97.67\%} & 69.77\% \\
mmlu-\allowbreak{}medical-\allowbreak{}genetics & 27 & 66.67\% & 70.37\% & 70.37\% & 64.20\% & 70.37\% & \textbf{96.30\%} & 81.48\% & \textbf{96.30\%} & 70.37\% \\
\bottomrule
\end{tabular*}
\end{table*}

\begin{table*}[!t]
\centering\footnotesize\renewcommand{\arraystretch}{0.95}
\setlength{\tabcolsep}{1.5pt}
\addtocounter{table}{-1}
\caption{Full RouterBench quality by original task label (continued).}
\begin{tabular*}{\textwidth}{@{}>{\raggedright\arraybackslash}p{0.33\textwidth}@{\extracolsep{\fill}}rrrrrrrrrr@{}}
\toprule
Task label & $n$ & kNN & SVM & MLP & MF & Elo & DC & Graph & \approach{} & Causal \\
\midrule
mmlu-\allowbreak{}miscellaneous & 147 & 63.95\% & 59.86\% & 69.39\% & 61.00\% & 59.86\% & \textbf{93.88\%} & 87.07\% & \textbf{93.88\%} & 69.39\% \\
mmlu-\allowbreak{}moral-\allowbreak{}disputes & 66 & 34.85\% & 31.82\% & 50.00\% & 33.33\% & 31.82\% & \textbf{74.24\%} & 56.06\% & \textbf{74.24\%} & 48.48\% \\
mmlu-\allowbreak{}moral-\allowbreak{}scenarios & 177 & 29.38\% & 20.34\% & 42.94\% & 26.55\% & 20.34\% & \textbf{75.71\%} & 50.28\% & \textbf{75.71\%} & 31.64\% \\
mmlu-\allowbreak{}nutrition & 78 & 62.82\% & 58.97\% & 66.67\% & 58.12\% & 58.97\% & \textbf{87.18\%} & 71.79\% & \textbf{87.18\%} & 67.95\% \\
mmlu-\allowbreak{}philosophy & 65 & 49.23\% & 50.77\% & 53.85\% & 53.33\% & 50.77\% & \textbf{87.69\%} & 72.31\% & \textbf{87.69\%} & 61.54\% \\
mmlu-\allowbreak{}prehistory & 59 & 50.85\% & 47.46\% & 64.41\% & 53.67\% & 47.46\% & \textbf{88.14\%} & 74.58\% & \textbf{88.14\%} & 57.63\% \\
mmlu-\allowbreak{}professional-\allowbreak{}accounting & 55 & 43.64\% & 32.73\% & 43.64\% & 35.76\% & 32.73\% & 65.45\% & \textbf{67.27\%} & 65.45\% & 36.36\% \\
mmlu-\allowbreak{}professional-\allowbreak{}law & 294 & 42.18\% & 35.37\% & 41.84\% & 35.26\% & 35.03\% & 59.86\% & 47.96\% & \textbf{66.55\%} & 46.94\% \\
mmlu-\allowbreak{}professional-\allowbreak{}medicine & 52 & 50.00\% & 44.23\% & 59.62\% & 47.44\% & 34.62\% & \textbf{92.31\%} & 69.23\% & \textbf{92.31\%} & 61.54\% \\
mmlu-\allowbreak{}professional-\allowbreak{}psychology & 116 & 50.86\% & 46.55\% & 55.17\% & 47.70\% & 46.55\% & \textbf{83.62\%} & 74.14\% & \textbf{83.62\%} & 57.76\% \\
mmlu-\allowbreak{}public-\allowbreak{}relations & 23 & 56.52\% & 56.52\% & 52.17\% & 56.52\% & 56.52\% & \textbf{86.96\%} & 78.26\% & \textbf{86.96\%} & 60.87\% \\
mmlu-\allowbreak{}security-\allowbreak{}studies & 48 & 54.17\% & 52.08\% & 56.25\% & 54.86\% & 52.08\% & \textbf{75.00\%} & 68.75\% & 74.31\% & 60.42\% \\
mmlu-\allowbreak{}sociology & 35 & 74.29\% & 74.29\% & 68.57\% & 73.33\% & 74.29\% & \textbf{91.43\%} & 74.29\% & \textbf{91.43\%} & 68.57\% \\
mmlu-\allowbreak{}us-\allowbreak{}foreign-\allowbreak{}policy & 21 & 76.19\% & 76.19\% & 71.43\% & 76.19\% & 76.19\% & \textbf{90.48\%} & 66.67\% & \textbf{90.48\%} & 85.71\% \\
mmlu-\allowbreak{}virology & 32 & 50.00\% & \textbf{53.12\%} & 40.62\% & \textbf{53.12\%} & \textbf{53.12\%} & 46.88\% & 40.62\% & 46.88\% & 46.88\% \\
mmlu-\allowbreak{}world-\allowbreak{}religions & 29 & 68.97\% & 68.97\% & 79.31\% & 68.97\% & 68.97\% & \textbf{93.10\%} & 82.76\% & \textbf{93.10\%} & 72.41\% \\
mtbench & 10 & 77.00\% & 76.00\% & 79.00\% & 75.67\% & 76.00\% & 74.00\% & \textbf{90.00\%} & 87.00\% & 78.00\% \\
mtbench-\allowbreak{}math & 6 & 40.00\% & 36.67\% & 36.67\% & 36.67\% & 40.00\% & 25.00\% & 31.67\% & \textbf{55.00\%} & 28.33\% \\
mtbench-\allowbreak{}reference & 5 & 46.00\% & 28.00\% & 24.00\% & 32.00\% & 28.00\% & 24.00\% & 34.00\% & \textbf{74.00\%} & 60.00\% \\
winogrande & 256 & 55.08\% & 51.56\% & 56.25\% & 52.60\% & 51.56\% & 49.61\% & 67.58\% & \textbf{86.20\%} & 57.42\% \\
\midrule
Overall & 7299 & 49.84\% & 47.98\% & 54.35\% & 48.24\% & 43.10\% & 64.32\% & 65.12\% & \textbf{78.20\%} & 58.42\% \\
\bottomrule
\end{tabular*}
\end{table*}

\section{Quality--cost trade-offs}
\label{app:cost-tradeoffs}
Throughout the cost tables and figures, $\uparrow$ means higher is preferred and $\downarrow$ means lower is preferred for that metric. Budget and quality-target columns specify evaluation conditions.
The cost sweep reuses each trained quality checkpoint and changes only the inference preference. Let $\widetilde{s}(q,m)$ be each method's candidate scores min--max normalized across its candidate support, and $\widetilde{c}_m$ the similarly normalized expected candidate costs. We select
\[
\begin{aligned}
\hat m(q)&=\arg\max_m\left[\alpha\widetilde{s}(q,m)-\beta\widetilde{c}_m\right],\\
\beta&=1-\alpha.
\end{aligned}
\]
Normalization uses a denominator floor of $10^{-12}$. For \approach{}, expected candidate costs are mean stored response costs in the fitting data, excluding validation queries. Baseline replay uses archived training costs, excluding recorded query texts from each method's validation split when available. On xRouteBench these costs use recorded input/output token counts and the archived candidate prices. On RouterBench they use the benchmark's recorded response costs carried through the adapter, as specified in Appendix~\ref{app:cost-metrics}. Test replay uses the selected candidate's stored response cost under the same respective convention. Test outcomes do not determine the expected-cost vector or~checkpoint~selection.

\subsection{Measured preference settings}
We apply the same five inference preferences to \approach{} and eight xRouteBench baselines, kNNRouter, SVMRouter, MLPRouter, MFRouter, EloRouter, Hybrid-LLM, RouterDC, and GraphRouter. RouterBench includes the same swept methods except Hybrid-LLM, whose original implementation could not be initialized with the available metadata. Smallest-LLM and Largest-LLM on xRouteBench, and CausalLM on both benchmarks, retain their single recorded policies. The sweep extends each method with a shared inference cost penalty while retaining its archived scoring rule, candidate support, and training settings. It is not a comparison of separately optimized versions of each method's original budget-control algorithm.
\begin{figure*}[!t]
\centering
\includegraphics[width=0.9\linewidth]{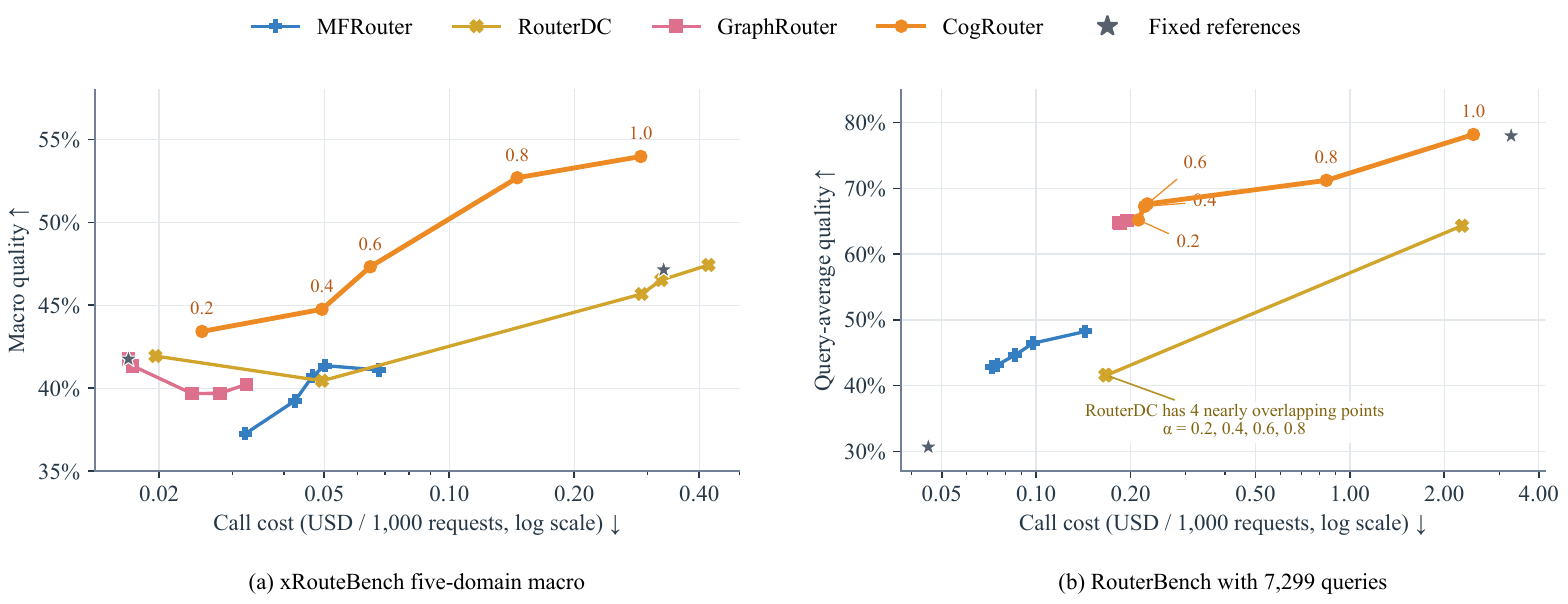}
\caption{Measured quality--cost curves for four selected methods on five-domain xRouteBench (4,331 requests) and RouterBench (7,299). \approach{}, MFRouter, RouterDC, and GraphRouter each use $\alpha\in\{0.2,0.4,0.6,0.8,1.0\}$ with $\beta=1-\alpha$. Labels identify \approach{}'s preferences. Lines connect consecutive settings. Four RouterDC points nearly overlap on RouterBench. Stars mark the fixed references in Table~\ref{tab:current-cost-anchors}. Quality weights domains equally on xRouteBench and requests equally on RouterBench. Costs weight requests and exclude router computation. Table~\ref{tab:current-cost-metrics} includes the full measured method comparison.}
\label{fig:method-quality-cost}
\end{figure*}
\begin{table}[!t]
\centering\footnotesize\setlength{\tabcolsep}{2pt}
\caption{All five measured preferences of \approach{}, averaged over three runs. Savings and retained quality are relative to $(1,0)$ in the same benchmark. Five-domain quality weights domains equally. Costs weight requests. RouterBench weights requests for both. Total USD is the mean replay bill for the complete test set.}
\label{tab:current-cost-preferences}
\begin{tabular}{lrrrrr}
\toprule
\multicolumn{6}{l}{\textit{Five-domain xRouteBench}} \\
$(\alpha,\beta)$ & Quality $\uparrow$ & \$/1K $\downarrow$ & \shortstack{Total\\USD $\downarrow$} & \shortstack{Cost\\saving $\uparrow$} & \shortstack{Quality\\retained $\uparrow$} \\
\midrule
(1.0, 0.0) & 53.98\% & 0.289 & 1.253 & 0.00\% & 100.00\% \\
(0.8, 0.2) & 52.69\% & 0.146 & 0.631 & 49.62\% & 97.62\% \\
(0.6, 0.4) & 47.32\% & 0.065 & 0.279 & 77.69\% & 87.67\% \\
(0.4, 0.6) & 44.76\% & 0.049 & 0.214 & 82.93\% & 82.92\% \\
(0.2, 0.8) & 43.42\% & 0.025 & 0.110 & 91.23\% & 80.45\% \\
\midrule
\multicolumn{6}{l}{\textit{RouterBench}} \\
$(\alpha,\beta)$ & Quality $\uparrow$ & \$/1K $\downarrow$ & \shortstack{Total\\USD $\downarrow$} & \shortstack{Cost\\saving $\uparrow$} & \shortstack{Quality\\retained $\uparrow$} \\
\midrule
(1.0, 0.0) & 78.20\% & 2.477 & 18.082 & 0.00\% & 100.00\% \\
(0.8, 0.2) & 71.22\% & 0.842 & 6.143 & 66.02\% & 91.08\% \\
(0.6, 0.4) & 67.64\% & 0.226 & 1.651 & 90.87\% & 86.49\% \\
(0.4, 0.6) & 67.27\% & 0.222 & 1.617 & 91.06\% & 86.02\% \\
(0.2, 0.8) & 65.20\% & 0.212 & 1.546 & 91.45\% & 83.38\% \\
\bottomrule
\end{tabular}

\end{table}

\subsection{Definitions and computation of cost-effectiveness metrics}
\label{app:current-cost-metrics}
\paragraph{Inputs, units, and fixed references.}
For a policy evaluated on $N$ requests, let $b_i$ be the recorded USD charge for its selected candidate on request $i$. Its reported call cost is $C=(1000/N)\sum_{i=1}^{N}b_i$, excluding router training and inference overhead. Quality $Q$ is a fraction that averages the five domain scores equally on xRouteBench and the request scores equally on RouterBench. Costs weight requests equally on both benchmarks. Table~\ref{tab:current-cost-anchors} supplies the weak and strong fixed-candidate references $(C_w,Q_w)$ and $(C_s,Q_s)$, with $C_s>C_w$ and $Q_s>Q_w$. Define
\begin{equation}
 x(C)=\frac{C-C_w}{C_s-C_w},\qquad
 p(Q)=\frac{Q-Q_w}{Q_s-Q_w}.
 \label{eq:cost-normalization}
\end{equation}
Thus $p=0$ and $p=1$ denote the weak and strong reference quality. Each method contributes its measured policy set $\mathcal S$, containing five preferences for \approach{} and each swept baseline listed in Appendix~\ref{app:cost-tradeoffs}, and one configuration for each fixed policy or CausalLM. Both references are added separately.

\paragraph{Raw mAPGR, clipped mAPGR, and CEI ($\uparrow$).}
Append both references to $\mathcal S$, merge equal-cost points by retaining the largest quality, and sort the resulting knots by cost as $(c_j,q_j)$. At every knot take the cumulative best quality $\bar q_j=\max_{i\leq j}q_i$. Let $M(C)$ interpolate $(c_j,\bar q_j)$ linearly and set $r_j=p(\bar q_j)$. Let $P(x)$ interpolate the knots $(x(c_j),r_j)$, and let $P_{\rm clip}(x)$ interpolate $(x(c_j),\min\{1,\max\{0,r_j\}\})$. Then
\begin{align}
 \mathrm{mAPGR}_{\rm raw}&=\int_0^1 P(x)\,dx,\notag\displaybreak[1]\\
 \mathrm{mAPGR}_{\rm clip}&=\int_0^1 P_{\rm clip}(x)\,dx,
 \label{eq:mapgr-definition}
\end{align}
\begin{equation}
 \mathrm{CEI}=100\,\mathrm{mAPGR}_{\rm clip}.\label{eq:cei-definition}
\end{equation}
\looseness=-1 These areas summarize recovery of the reference quality gap across a uniform cost interval. Raw recovery can exceed one when routing exceeds the strong reference. Clipped mAPGR lies in $[0,1]$ and CEI in $[0,100]$. CEI is a rescaling of the clipped area, not an independent metric. Clipping is applied to knot heights \emph{before} interpolation, rather than to the interpolated curve.

\paragraph{CQT50 and CQT80 ($\downarrow$).}
On the same cumulative-best curve, define the cost of recovering a fraction $\tau$ of the reference quality gap as
\begin{equation}
 \begin{aligned}
 \mathrm{CQT}_{100\tau}={}&\inf\bigl\{C\in[C_w,C_s]:\\
 &\quad M(C)\geq Q_w+\tau(Q_s-Q_w)\bigr\},\\
 &\tau\in\{0.5,0.8\}.
 \end{aligned}
 \label{eq:cqt-definition}
\end{equation}
\looseness=-1 We invert each linear segment to obtain the minimum such cost, in USD per 1,000 requests. If the target is already reached at $C_w$, the reported value is $C_w$. The targets recover 50\% or 80\% of the \emph{gap}. They are not absolute quality thresholds of 50\% or 80\%. Both targets are feasible because the strong reference is included.

These knot-interpolation summaries depend on the retained measurement locations, not only on the attainable policy set. Adding a dominated knot can lower mAPGR and CEI or raise CQT while leaving the attainable frontier unchanged. For example, with normalized references $(0,0)$ and $(1,1)$, adding the dominated point $(0.5,0)$ changes CEI from $50$ to $25$ and CQT50 from $0.5$ to $0.75$, although the reference mixture still attains quality $C$ at cost $C\in[0,1]$. Thus CQT is a threshold on $M$, not the minimum achievable mixture cost. The envelope-based metrics below provide the latter interpretation.

\paragraph{AIQ ($\uparrow$), expected budgets, and absolute quality targets.}
AIQ uses the upper concave quality envelope $F(C)$ of $\mathcal S$ and the references. Equivalently, writing \mbox{their original points as $(c_j,q_j)$},
\begin{align}
 F(C)&=\max_{\lambda_j\geq0}\biggl\{\sum_j\lambda_j q_j:\notag\\
 &\qquad\sum_j\lambda_j=1,\ \sum_j\lambda_j c_j\leq C\biggr\},\notag\displaybreak[1]\\
 \mathrm{AIQ}&=\frac{1}{C_s-C_w}\int_{C_w}^{C_s}F(C)\,dC.
 \label{eq:aiq-definition}
\end{align}
AIQ is the average quality over a uniform reference cost interval, displayed as a percentage. Unlike the cumulative-best curve used for mAPGR and CQT, $F$ selects the best attainable mixtures across all supplied policies. If no measured point improves the fixed-reference envelope on this interval, AIQ equals $(Q_w+Q_s)/2$. Equal five-domain baseline AIQ need not imply equal routing quality.

The supplementary budget table reports $100F(B)\%$ at budget $B$, and the absolute-target table reports
\begin{equation}
 C^*(q)=\inf\{C\geq\min_j c_j:F(C)\geq q\},
 \label{eq:absolute-target-cost}
\end{equation}
\looseness=-1 using \approach{}'s five preferences and the same references. Here $q$ is an absolute quality target, unlike the relative gap targets in CQT. Budgets below the cheapest supplied policy and targets above the largest supplied quality are \mbox{marked with a dash}.

\begin{table}[!t]
\centering\small
\caption{Fixed-candidate cost references used for normalization. Each benchmark lists its weak reference first and strong reference second. These reporting references do not select router checkpoints or inference preferences.}
\label{tab:current-cost-anchors}
\begin{tabular}{lrr}
\toprule
\multicolumn{3}{l}{\textit{Five-domain xRouteBench}} \\
Fixed reference & Quality $\uparrow$ & \$/1K $\downarrow$ \\
\midrule
gpt-oss-20b & 41.76\% & 0.017 \\
llama-4-maverick & 47.14\% & 0.328 \\
\midrule
\multicolumn{3}{l}{\textit{RouterBench}} \\
Fixed reference & Quality $\uparrow$ & \$/1K $\downarrow$ \\
\midrule
mistralai/mistral-7b-chat & 30.66\% & 0.045 \\
gpt-4-1106-preview & 77.99\% & 3.267 \\
\bottomrule
\end{tabular}

\end{table}

Table~\ref{tab:current-cost-metrics} summarizes the complete available policy sets together with the common references, rather than only the four methods selected for the figure. Every swept method contributes all five preferences. Fixed policies and CausalLM contribute one point each. Most five-domain baseline AIQ values are set by the fixed-reference envelope, whereas RouterDC slightly improves that envelope. Equal AIQ values therefore do not imply identical routing behavior.

\subsection{Expected budgets and quality targets}
The following tables summarize mixtures of the five measured preferences and the fixed references. They are interpolated expectations. A dash denotes an unattainable target.

\begin{table}[!t]
\centering\footnotesize\setlength{\tabcolsep}{2pt}
\caption{Expected quality at specified call budgets using \approach{}'s complete five-preference sweep and the fixed references. Columns are budget conditions, in USD per 1,000 requests.}
\label{tab:current-cost-budget-quality}
\begin{tabular}{lrrrrr}
\toprule
\multicolumn{6}{l}{\textit{Five-domain xRouteBench}} \\
\shortstack[l]{Budget\\(USD/1K)} & \$0.025 & \$0.050 & \$0.100 & \$0.200 & \$0.300 \\
Quality $\uparrow$ & 43.35\% & 45.88\% & 49.67\% & 53.18\% & 53.98\% \\
\midrule
\multicolumn{6}{l}{\textit{RouterBench}} \\
\shortstack[l]{Budget\\(USD/1K)} & \$0.100 & \$0.250 & \$0.500 & \$1.000 & \$2.500 \\
Quality $\uparrow$ & 42.01\% & 67.78\% & 69.23\% & 71.90\% & 78.20\% \\
\bottomrule
\end{tabular}

\end{table}

\begin{table}[!t]
\centering\footnotesize\setlength{\tabcolsep}{2pt}
\caption{Minimum expected call cost for absolute quality targets using the same five-preference policy family and fixed references. Costs are USD per 1,000 requests.}
\label{tab:current-cost-target-cost}
\begin{tabular}{lrrrrr}
\toprule
\multicolumn{6}{l}{\textit{Five-domain xRouteBench}} \\
Target quality & 42.00\% & 45.00\% & 47.00\% & 50.00\% & 53.00\% \\
\shortstack[l]{Cost (USD/1K)\\$\downarrow$} & 0.018 & 0.041 & 0.061 & 0.105 & 0.180 \\
\midrule
\multicolumn{6}{l}{\textit{RouterBench}} \\
Target quality & 50.00\% & 60.00\% & 70.00\% & 75.00\% & 78.00\% \\
\shortstack[l]{Cost (USD/1K)\\$\downarrow$} & 0.138 & 0.187 & 0.632 & 1.727 & 2.430 \\
\bottomrule
\end{tabular}

\end{table}

\begingroup
\section{Controlled query representations}
\label{app:rebuttal-representations}

\paragraph{Question and setup}
We test the contribution of the query representation while keeping the downstream router fixed. The original input uses the final-layer, last-valid-token state of frozen Qwen3-Embedding-0.6B followed by L2 normalization. Comparing the original and standard extraction paths within the same forward pass gives zero maximum absolute difference on all 7,299 RouterBench test queries. Thus, the learned projection and query--candidate scores express the routing-specific suitability in the submitted model.

The following experiments change the query input only. Encoder weights, tokenization, candidate inputs, matching architecture, objective, initialization, query order, update budget and validation rule are held fixed. Each layer uses last-valid-token pooling and L2 normalization. Layer 14 is the prespecified comparison; a separate search over layers 7, 14 and 21 selects a layer using mean source-validation quality. Table~\ref{tab:rebuttal-layers} presents two exploratory settings chosen after the six-setting comparison. Values are test-quality percentages averaged over three runs; $\pm$ denotes sample standard deviation.

\noindent The corresponding results appear in main-text Table~\ref{tab:rebuttal-layers}.

On Generic, layer 14 raises quality by 1.962 percentage points. Removing only the final RMSNorm does not reproduce this gain, supporting the role of the internal representation in this case. RouterBench gains 0.108 points with validation-selected layer 21. These are follow-up input variants; the submitted model uses the standard final output.

\paragraph{Complementary information at fixed capacity}
All fusion arms use two concatenated 1,024-dimensional inputs and the same matching architecture, parameter count and training budget. We compare standard+standard, standard+internal, and standard+shuffled internal. Shuffling stays within each training, validation or test partition. Three permutations are averaged within each run before aggregation. Internal layers follow the preceding validation selection.

\noindent The corresponding results appear in main-text Table~\ref{tab:rebuttal-fusion}.

The real internal input exceeds both control means in these settings. Generic gains 2.878 points over duplicated standard input and 3.626 points over shuffled input. This comparison links the gain to query-specific supplementary information rather than additional head capacity alone.

\paragraph{Conventional encoder replacement}
Replacing the query encoder with BGE-M3 while keeping the 1,024-dimensional interface, Qwen candidate-description inputs and downstream training fixed gives $78.287\pm0.734$ on Generic and $78.257\pm0.031$ on RouterBench, compared with $78.021\pm0.124$ and $78.219\pm0.008$ for Qwen standard outputs. The matching design therefore operates with either conventional encoder. Encoder replacement varies architecture, pretraining and tokenization together; the same-encoder layer control above isolates the extraction choice more directly.

\section{Direct input visualizations and neighborhood routing}
\label{app:rebuttal-visualization}
\setlength{\floatsep}{16pt}
\setlength{\textfloatsep}{16pt}

We compare the inputs themselves, complementing the input-versus-supervised-score prestudy. Each pair in Figure~\ref{fig:rebuttal-inputs} displays the same 600 sampled test queries. PCA is fitted independently on the training fit partition for each representation. Color shows recorded quality for candidate A minus candidate B, with the pair chosen using the largest quality-difference variance in the fit partition. Candidate names are recorded below. Generic and RouterBench are exploratory cases selected after the preceding layer experiment.

\begin{figure}[!t]
\centering
\textbf{Generic}\par
\includegraphics[width=\linewidth]{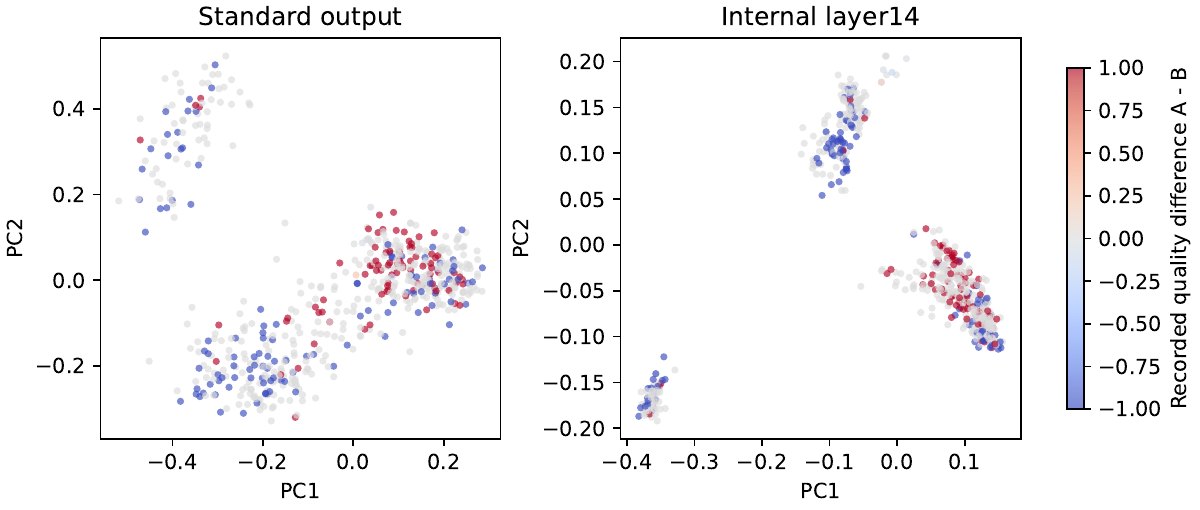}\par
{\scriptsize A = llama-3-8b-instruct-lite; B = rnj-1-instruct}\par\vspace{6pt}
\textbf{RouterBench}\par
\includegraphics[width=\linewidth]{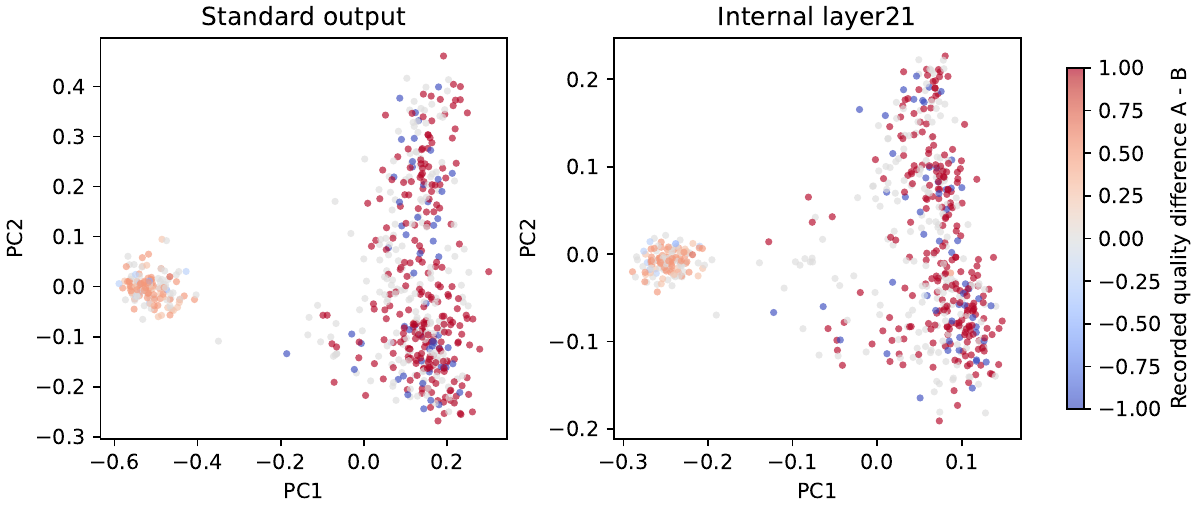}\par
{\scriptsize A = claude-v2; B = mistralai/mistral-7b-chat}\par
\caption{Direct comparison of standard output and internal-layer inputs, using layer 14 for Generic and layer 21 for RouterBench. Independent PCA fits mean that distances across panels are not directly comparable.}
\label{fig:rebuttal-inputs}
\end{figure}

Generic's internal-layer projection shows more compact groups, with some preference colors remaining mixed. RouterBench retains a broad mixed region in both views. We therefore quantify routing in the original feature spaces: for each test query, cosine $k$NN retrieves $k=10$ fit-partition queries, averages their candidate-quality vectors, and selects the candidate with the highest mean. No matching head is fitted in this evaluation.

\begin{table}[!t]
\centering\footnotesize\setlength{\tabcolsep}{3pt}
\caption{Nearest-neighbor routing quality (\%) for the illustrated cases.}
\label{tab:rebuttal-knn}\renewcommand{\arraystretch}{1.4}
\begin{tabular}{lrrr}
\toprule Dataset & Standard & Internal layer & Layer\\\midrule
Generic & 73.551 & 76.118 & 14\\
RouterBench & 72.767 & 73.383 & 21\\\bottomrule
\end{tabular}
\end{table}

The internal-layer neighborhoods improve routing in both illustrated cases under the same simple selection rule. This supports the presence of usable candidate-preference information in these inputs beyond a visual impression from the two-dimensional projection.

\section{Matched supervision and candidate-fusion controls}
\label{app:rebuttal-objectives}

\paragraph{Method-specific baselines and controlled comparisons}
The main comparisons follow the released, method-specific LLMRouter configurations documented in Appendix~\ref{app:baseline-provenance}. A neighbor classifier, a dual-contrastive router and a graph model have different fitting procedures and loss structures. Imposing one optimizer, minibatch definition or stopping rule would change these procedures. We retain the released settings while sharing evaluation queries, candidate pools and metrics. To attribute effects within our model, the supplementary comparisons instead fix the inputs and matching architecture and change the objective only.

Within each encoder condition, the controls share candidate inputs, head, initialization, query order, Adam with learning rate 0.001, query batch size 64, dimension 128, a 20-epoch budget and validation-quality checkpoint selection. The original submitted router uses batches of 64 preference pairs and validation pair-loss early stopping. These additional controls answer the matched-training question separately from the original whole-method comparison.

\paragraph{Best-versus-worse comparisons}
The pairwise logistic loss is an established ranking loss. Our supervision retains every exact-best candidate against every strict loser and averages pair losses within each query. For qualities $(1,1,0)$, the comparisons are $(1,3)$ and $(2,3)$, with no ordering between candidates 1 and 2. Each informative query has unit total weight. Quality BCE predicts the recorded quality, including bounded soft targets. The multi-positive control uses the same best and loser sets as tied-best but changes loss aggregation. It tests the objective choice; full RouterDC additionally uses sample--sample learning.

\begin{table}[!t]
\centering\footnotesize\setlength{\tabcolsep}{2.5pt}
\caption{Selected objective comparisons. Quality (\%) is mean $\pm$ sample SD over three runs. Rows illustrate effects within each fixed encoder condition.}
\label{tab:rebuttal-objectives-sd}\renewcommand{\arraystretch}{1.4}
\begin{tabular}{lrrr}
\toprule Encoder / dataset & Tied-best & Quality BCE & Multi-positive\\\midrule
Qwen / LoCoMo & $27.374\pm0.050$ & $26.168\pm0.725$ & $27.293\pm0.581$\\
Qwen / Geometry3K & $43.716\pm1.893$ & $40.437\pm6.825$ & $43.716\pm3.786$\\
BGE / Geometry3K & $45.902\pm0.000$ & $42.077\pm6.625$ & $45.355\pm0.946$\\\bottomrule
\end{tabular}
\end{table}

Tied-best exceeds BCE by 1.206--3.825 points in these selected cases and matches or exceeds the multi-positive mean. With the encoder and matching model fixed within each comparison, these differences provide evidence for the supervision choice in these settings.

\paragraph{Description fusion and uncertainty}
We separately compare query-gated descriptions against identities alone and a learned global gate. On Generic, dynamic fusion reaches $78.021\%$, versus $77.370\%$ for identities alone and $77.864\%$ for the global gate. The corresponding differences and conditional 95\% intervals are $+0.651$ points $[0.151,1.141]$ and $+0.158$ points $[-0.189,0.504]$.

Intervals use 10,000 paired resamples of queries, or original task clusters on RouterBench, conditional on the three fitted models and without multiplicity correction. The Generic identity comparison supports the contribution of the description-fusion module. The dynamic-versus-global interval includes zero, so it does not isolate a reliable gain from query dependence alone. Gating is a secondary design choice; the main supervision question is how to retain valid alternatives when several candidates answer equally well.

\raggedbottom
\onecolumn
\raggedbottom
\setlength{\intextsep}{4pt}
\setlength{\abovecaptionskip}{3pt}
\setlength{\belowcaptionskip}{2pt}
\linespread{0.97}\selectfont
\setlength{\abovedisplayskip}{4pt}
\setlength{\belowdisplayskip}{4pt}

\section{Transfer between datasets}
\label{app:rebuttal-transfer}\vspace{-5pt}
\noindent\begin{minipage}[t]{\dimexpr(\textwidth-\columnsep)/2\relax}
\vspace{0pt}\setlength{\parindent}{1em}\setlength{\baselineskip}{11.44pt}\setlength{\parskip}{0pt}
\paragraph{Source-only fitting}\looseness=-1 We train on one xRouteBench dataset and evaluate on the test queries of another, using the shared pool of 18 candidates. Training and checkpoint selection use only the source dataset. No target labels are used for fitting or selection. This tests transfer of the learned query--candidate relationship beyond the dataset supplying supervision.

\looseness=-1 We evaluate all 20 directed transfers among Generic, LoCoMo, Geometry3K, MathVista and TimeSeries. Geometry3K and MathVista are both multimodal datasets, so the evaluation includes both cross-category and within-category dataset transfer. Table~\ref{tab:rebuttal-transfer} reports three selected directions discussed in the response, including two different source categories transferred to Generic.

\looseness=-1 CogRouter has the highest mean in these directions. Its margin over the strongest displayed baseline is 0.41 points for LoCoMo$\rightarrow$Generic, 1.39 points for TimeSeries$\rightarrow$Generic and 3.67 points for Geometry3K$\rightarrow$MathVista.
\end{minipage}\hfill%
\begin{minipage}[t]{\dimexpr(\textwidth-\columnsep)/2\relax}
\vspace{0pt}\setlength{\parindent}{1em}\setlength{\baselineskip}{11.44pt}\setlength{\parskip}{0pt}
\noindent\textls[-22]{These source-only evaluations show that the learned scoring function can transfer to target datasets without target-specific fitting.}

\paragraph{Comparison settings}\looseness=-1 All methods share source splits and validation-quality selection while retaining their own architectures. MFRouter and GraphRouter use frozen Qwen features. RouterDC trains its mDeBERTa encoder with the documented correction to its contrastive loss mask. CogRouter reuses the query-balanced, source-trained checkpoints. These comparisons evaluate the complete methods rather than changing one component in a shared model.

\paragraph{Scope of the transfer evidence}
\looseness=-1 Across all 20 directions, CogRouter has higher mean quality than MFRouter in 18 directions and GraphRouter in 16. Against RouterDC, it has eight higher means and one tie. The selected examples demonstrate successful transfer, while the broader comparison indicates that the strongest method depends on the source and target datasets. No target-domain adaptation is needed for the improvements shown in Table~\ref{tab:rebuttal-transfer}.
\end{minipage}\par
\begin{table}[H]
\centering\small\renewcommand{\arraystretch}{1.0}\setlength{\tabcolsep}{12pt}
\caption{\textls[-35]{Selected source-to-target transfers. Target quality (\%) is mean $\pm$ sample SD over three runs. Bold denotes the highest displayed mean.}}
\label{tab:rebuttal-transfer}
\begin{tabular}{lrrrr}
\toprule Source $\rightarrow$ target & CogRouter & MFRouter & RouterDC & GraphRouter\\\midrule
LoCoMo $\rightarrow$ Generic & $\mathbf{71.71}\pm1.57$ & $59.22\pm0.35$ & $71.30\pm0.03$ & $66.18\pm8.69$\\
TimeSeries $\rightarrow$ Generic & $\mathbf{72.04}\pm0.93$ & $55.12\pm0.38$ & $70.65\pm1.08$ & $66.54\pm9.92$\\
Geometry3K $\rightarrow$ MathVista & $\mathbf{45.67}\pm4.04$ & $35.00\pm0.00$ & $42.00\pm0.00$ & $39.67\pm8.08$\\\bottomrule
\end{tabular}
\end{table}
\vspace{-4pt}
\section{Online routing latency and serving cost}
\label{app:rebuttal-efficiency}\vspace{-5pt}
\noindent\begin{minipage}[t]{\dimexpr(\textwidth-\columnsep)/2\relax}
\vspace{0pt}\setlength{\parindent}{1em}\setlength{\baselineskip}{11.44pt}\setlength{\parskip}{0pt}
\paragraph{What the router adds}We measure the online routing path separately from candidate answer generation, accounting for the overhead omitted by candidate-call costs alone. Measurements use one NVIDIA GeForce RTX 4090, an FP32 encoder, batch size one, two CPU threads and three timing rounds. Candidate descriptions are cached offline. All 1,824 timing-panel queries reproduce the cached routing decisions.\par\vspace{9pt}

\begin{table}[H]
\centering\footnotesize\setlength{\tabcolsep}{3pt}
\caption{\looseness=-1 Warm routing latency in seconds. Means are weighted by test-query length strata. P95 is the unweighted timing-panel percentile.}
\label{tab:rebuttal-latency}\setlength{\tabcolsep}{5pt}
\begin{tabular}{lrrrr}
\toprule Dataset & Panel size & \shortstack{Full path\\mean} & Panel P95 & \shortstack{CPU matching\\mean}\\\midrule
Generic & 256 & 0.027526 & 0.029269 & 0.000386\\
LoCoMo & 256 & 0.029784 & 0.030672 & 0.000398\\
Geometry3K & 61 & 0.027108 & 0.027464 & 0.000388\\
MathVista & 100 & 0.027732 & 0.028060 & 0.000387\\
TimeSeries & 127 & 0.031049 & 0.034766 & 0.000390\\
RouterBench & 1,024 & 0.028248 & 0.030993 & 0.000350\\\bottomrule
\end{tabular}
\end{table}

\looseness=-1 The continuous path includes tokenization, transfers, encoding and matching. On RouterBench, encoding alone averages 0.027183 seconds and CPU matching 0.000350 seconds. Stages are timed separately, so their means need not sum to the continuous-path mean. Candidate generation, network communication, queueing and cold starts are outside this measurement. The measured overhead therefore includes both query encoding and model selection, with encoding dominating computation.
\end{minipage}\hfill%
\begin{minipage}[t]{\dimexpr(\textwidth-\columnsep)/2\relax}
\vspace{0pt}\setlength{\parindent}{1em}\setlength{\baselineskip}{11.44pt}\setlength{\parskip}{0pt}
\setlength{\abovedisplayskip}{2pt}\setlength{\belowdisplayskip}{2pt}\paragraph{Cost including routing computation}\looseness=-1 Let $P$ be the hourly USD price of the allocated device and host resources, and $u$ the effective serial utilization. If $\bar t$ is the measured mean routing time in seconds and $\bar c_{\mathrm{candidate}}$ the archived mean candidate-call cost per request, the estimated cost per 1,000 requests is
\begin{equation}
C_{1000}=1000\bar c_{\mathrm{candidate}}+
\frac{1000\bar t}{3600}\frac{P}{u}.
\label{eq:rebuttal-serving-cost}
\end{equation}\vspace{-4pt}

\begin{table}[H]
\centering\footnotesize\setlength{\tabcolsep}{3pt}
\caption{\looseness=-1 Cost components in USD per 1,000 requests. The last column multiplies $P/u$. Candidate costs use archived prices and token counts over the full test set.}
\label{tab:rebuttal-serving-cost}\setlength{\tabcolsep}{7pt}\renewcommand{\arraystretch}{1.02}
\begin{tabular}{lrr}
\toprule Dataset & Candidate-call cost & Routing coefficient\\\midrule
Generic & 0.252382 & 0.0076460\\
LoCoMo & 0.431836 & 0.0082732\\
Geometry3K & 0.594379 & 0.0075301\\
MathVista & 0.406917 & 0.0077032\\
TimeSeries & 0.649662 & 0.0086246\\
RouterBench & 2.541887 & 0.0078466\\\bottomrule
\end{tabular}
\end{table}

For RouterBench, this gives $2.541887+0.0078466P/u$ USD per 1,000 requests. Keeping the device price and utilization explicit allows the measured routing overhead to be included under different deployment prices. This estimate combines the historical candidate-call cost with measured routing computation; a full-answer latency measurement would additionally require the candidate-generation and serving-system times.
\end{minipage}\par
\endgroup

\end{document}